%% file: cas-sc-template.tex
\documentclass[times,review,10pt]{elsarticle}

\usepackage{multirow}
\usepackage{graphicx}
\usepackage{color}
\usepackage{booktabs}
\usepackage{makecell}
\usepackage{array}
\usepackage{amsmath}
\usepackage{graphicx}
\usepackage{caption}
\usepackage{amssymb}
\usepackage{calc}
\usepackage{xcolor}

\def\tsc#1{\csdef{#1}{\textsc{\lowercase{#1}}\xspace}}
\tsc{WGM}
\tsc{QE}
\definecolor{gr}{RGB}{39, 150, 39}
\definecolor{revisonblue}{RGB}{0, 112, 192}
\newcommand{\tyma}[1]{{\color {black} #1}}
\newcommand{\xf}[1]{{\color {black} #1}}

\newcommand{\gain}[1]{\makebox[0pt][l]{\textcolor{gr}{\tiny\textbf{$\uparrow\mkern1mu#1$}}}}

\newcommand{\revision}[1]{{\color {black} #1}}

\begin{document}


\title{\xf{AnoCalib: Unified Anomaly-aware Feature Calibration for Zero-shot \revision{Industrial} Anomaly Detection}}



%

\author[1]{Tianyi Ma}
\author[2]{Feng Xue}
\author[1]{Dayou Huang}
\author[1]{Xurui Li}
\author[1]{Shilei Zeng}
\author[1]{Yuyi Tian}
\author[1]{Yu Zhou\corref{cor1}}


\ead{yuzhou@hust.edu.cn}



\affiliation[1]{organization={HuaZhong University of Science and Technology},
            city={Wuhan},
            state={Hubei},
            country={China}}
\affiliation[2]{organization={University of Trento},
            city={Trento},
            country={Italy}}






\cortext[cor1]{Corresponding author}

\begin{abstract}

\revision{
Zero-shot industrial anomaly detection (ZSAD) aims to localize industrial defects without requiring training data from target domains. Its performance hinges on powerful vision foundation models (VFMs), coupled with scoring mechanisms that measure either cross-image region discrepancy (e.g., MuSc) or image-text similarity (e.g., WinCLIP). These scoring strategies ultimately depend on the extent to which VFM features can discriminate anomalies from normal ones. However, VFMs are primarily optimized for semantic recognition of common object categories, and they lack the inherent capability to perceive and represent the wide variety of visual anomalies existing in industrial scenarios.
To address this issue, we propose Anomaly-aware Feature Calibration, short for \textbf{\textit{AnoCalib}}, 
a plug‑and‑play and test-time learnable method for boosting ZSAD via enhanced normal-abnormal discrimination.
It integrates three key parts: (i) a test‑time trainable adapter that injects anomaly awareness into VFMs; (ii) a calibration loss with three objectives, namely,
aligning features with prompts, distinguishing different anomalies, and enhancing hard‑sample discriminability; (iii) a label‑free cold‑start strategy that automatically selects pseudo-normal images and synthesizes pseudo-anomalies for test-time training.
Extensive experiments show AnoCalib consistently improves multiple ZSAD frameworks, raising F1 and AUPRO by 22.9\% and 11.0\% for AnomalyCLIP, and by 4.4\% and 1.4\% for MuSc.}
Code will be released on Github. Code is available at https://github.com/HUST-SLOW/AnoCalib.
\end{abstract}




\maketitle
\input{sec/1_intro_v3}

\input{sec/2_Related_work}
\input{sec/3_Method_v3}

\input{sec/4_Experiments}

\input{sec/5_Conclusion}

\section*{Declaration of generative AI and AI-assisted technologies in the manuscript preparation process}
During the preparation of this work the authors used Gemini in order to improve language readability and polish the English writing. After using this service, the authors reviewed and edited the content as needed and take full responsibility for the content of the published article.

\section*{Author Contributions}

\noindent
\textbf{Tianyi Ma}: Methodology, Writing-original draft, Visualization\\
\textbf{Feng Xue}: Visualization, Writing-original draft\\
\textbf{Dayou Huang}: Original draft, Visualization  \\
\textbf{Xurui Li}: Visualization, Writing-original draft  \\
\textbf{Shilei Zeng}: Validation, Visualization \\
\textbf{Yuyi Tian}: Visualization \\
\textbf{Yu Zhou}: Funding acquisition, Validation, Supervision  \\








\bibliographystyle{unsrt}

\bibliography{cas-refs}



\end{document}

%% file: sec/1_intro_v3.tex
\section{Introduction}
\label{sec:intro}

\xf{
In industrial visual inspection \cite{luo2025exploring,cao2023collaborative},
zero-shot anomaly detection (ZSAD) \cite{jeong2023winclip,li2023zero,ma2025aa} is highly valuable because it can directly identify and localize \revision{abnormal} regions in test images without requiring anomaly annotations from the target categories.
This greatly reduces the deployment cost of defect inspection systems.
The recent progress of ZSAD has been largely driven by advances in vision foundation models (VFMs),
such as the CLIP family \cite{radford2021learning},
which learns cross-modal representations through large-scale image-text contrastive pre-training,
and the DINO family \cite{caron2021dino,oquab2024dinov2},
which provides highly generalizable visual features via self-supervised learning.
Based on these pre-trained VFMs,
existing industrial ZSAD methods typically first extract transferable region features and then design a dedicated scoring mechanism to produce anomaly maps,
namely pixel-level anomaly score maps.

\begin{figure}[!t]
    \centering
    \includegraphics[width=1.0\linewidth]{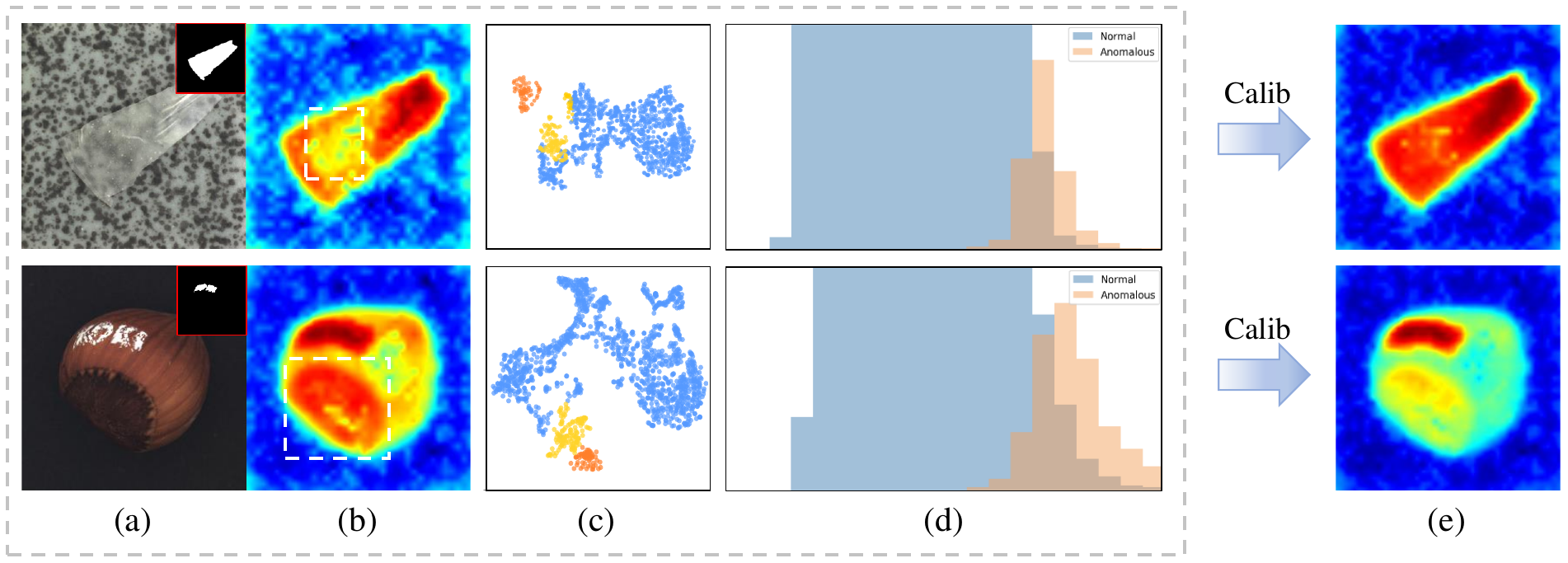}
    \caption{\tyma{(a) Input image with ground-truth mask inset. (b) Anomaly map from an existing ZSAD method; white dashed boxes mark confused regions. (c) t‑SNE of patch features from the image in (a). 
    (d) Anomaly-score distributions of normal and \revision{abnormal} patches, showing an ambiguous decision boundary. (e) Anomaly map after calibration, with clearer localization and reduced confusion.}}
    \label{fig:full-width} 
\end{figure}

From the perspective of scoring process design,
mainstream ZSAD methods can be roughly grouped into two paradigms.
The \textbf{first} is represented by WinCLIP \cite{jeong2023winclip} and AnomalyCLIP \cite{zhouanomalyclip},
which leverage CLIP’s image-text alignment capability and characterize anomalies through the similarity between image features and normal/\revision{abnormal} text prompts. 
The \textbf{second} is represented by MuSc \cite{li2024musc,li2025muscv2zeroshotmultimodalindustrial}, which does not rely on text prompts,
but instead performs mutual scoring across unlabeled test images:
normal regions usually find more similar neighbors in other images,
while \revision{abnormal} regions tend to be more isolated.
Despite their strong performance, both paradigms are still limited by the weak anomaly awareness of off-the-shelf VFM features.
\revision{Existing VFMs prioritize broad object semantics over subtle anomaly cues. Consequently, they blur the boundary between normal and \revision{abnormal} regions}:
uncommon yet normal patterns caused by illumination variation or noise may be flagged as anomalies, while subtle \revision{abnormal} regions are easily missed,
as evidenced in Fig. \ref{fig:full-width}.
\tyma{As shown in Fig. \ref{fig:full-width}(c), VFM features are heavily entangled and fail to distinctively separate normal and \revision{abnormal} patches. This feature-level entanglement directly translates to the heavily overlapping anomaly score distributions depicted in Fig. \ref{fig:full-width}(d).}

\revision{Based on these observations, we argue that industrial anomaly detection demands more discriminative features than standard pre-trained ViTs can provide. To address this, we propose Anomaly-aware Feature Calibration (AnoCalib), a plug‑and‑play, test-time learnable method that sharpens normal‑abnormal discrimination to boost ZSAD performance.
It consists of three parts:
(1) a test‑time trainable lightweight adapter injected into VFMs to endow them with anomaly awareness;
(2) a feature calibration loss that jointly calibrates normal and abnormal features through three objectives: aligning features with their corresponding text prompts, separating different anomaly instances, and refining the decision boundary via hard samples; and (3) a label‑free cold‑start self‑bootstrapping strategy that automatically selects pseudo‑normal images and synthesizes pseudo‑anomalies for adapter training. AnoCalib learns anomaly‑aware discriminative features that generalize across ZSAD methods. As illustrated in Fig.\ref{fig:full-width}(e), the calibrated feature effectively mitigates the false positive and false negative for patches located near the decision boundary.  
Extensive experiments on MVTec AD and VisA verify the effectiveness of AnoCalib. When integrated with AnomalyCLIP, AnoCalib improves pixel-level F1 by 22.9\% on MVTec AD and 13.7\% on VisA, and AUPRO by 11.1\% and 4.0\%, respectively. When applied to MuSc, it also achieves state-of-the-art performance, confirming its efficacy across different ZSAD paradigms.}
}

In summary, the major contributions of our work are:
\begin{itemize}
\item \revision{We propose AnoCalib, a plug‑and‑play, test-time learnable method, which can be seamlessly integrated into both CLIP-based and MuSc-like ZSAD methods, thereby endowing VFMs with anomaly awareness and sharpening normal-abnormal discrimination.}
\item \revision{Extensive experiments demonstrate that AnoCalib consistently improves diverse ZSAD methods, achieving up to a 22.9\% increase in pixel-level F1 and 11.0\% in AUPRO on MVTec AD, substantially enhancing classification and segmentation capabilities to ensure practical industrial deployment.}
\end{itemize}

%% file: sec/2_Related_work.tex
\section{Related Work}

\subsection{Zero-shot anomaly detection}
\tyma{Recent advances in zero-shot anomaly detection (ZSAD)~\cite{kim2026generalizing,ma2026papl} are predominantly driven by Vision Foundation Models (VFMs)~\cite{radford2021learning}. Existing methodologies generally formulate anomaly scoring along two main directions: image-text similarity and cross-image region discrepancy. The first direction focuses on the image-text similarity paradigm. While early attempts like WinCLIP~\cite{jeong2023winclip}, APRIL-GAN~\cite{chen2023april} rely on handcrafted text ensembles to match normal and abnormal concepts, subsequent works such as DyC-CLIP~\cite{chen2026dyc}, AnomalyCLIP~\cite{zhouanomalyclip}, and TokenCLIP~\cite{zhou2025tokenclip} explore fine-grained descriptions and token-wise learnable prompts to better capture universal anomaly semantics. ClipSAM~\cite {li2025clipsam} collaboratively leverages CLIP \cite {chen2024clip} and SAM \cite {kirillov2023segment} to harness CLIP's semantic understanding and SAM's fine-grained segmentation strengths. The second direction, exemplified by MuSc~\cite{li2024musc} and MRAD\textcolor{blue}{~\cite{xu2026mrad}}, adopts the cross-image region discrepancy paradigm. Both methods bypass explicit language prompts by designing sophisticated visual metrics or memory-driven retrievals to evaluate region-wise differences among unlabeled test images. Meanwhile, MVP-PCLIP~\cite{cheng2025toward} extends zero-shot anomaly detection to 3D point cloud datasets, broadening the applicability of VFM-based paradigms beyond 2D images. Furthermore, recent pioneering efforts like Anomaly-OV~\cite{xu2025towards} and AnomalyVLM~\cite{cao2025personalizing} attempt to leverage Multimodal Large Language Models (MLLMs) for complex anomaly reasoning.
Despite their distinct formulations, these paradigms share a critical bottleneck: their performance is inherently limited by how well the frozen VFM features separate abnormal from normal regions. \revision{VFMs are mainly trained for general semantic recognition, not for subtle anomaly cues. As a result, their frozen features may blur the boundary between normal and abnormal regions.} To address this issue, we propose AnoCalib, a unified anomaly-aware feature calibration framework. Rather than designing more complex downstream scoring mechanisms, AnoCalib explicitly calibrates the upstream feature space at test time. \revision{AnoCalib inserts lightweight adapters into the frozen VFM to calibrate its feature space. This improves anomaly awareness and allows AnoCalib to work as a plug-and-play module for different ZSAD pipelines.}}

\subsection{Test Time Adaptation}
\tyma{Test-Time Adaptation (TTA) aims to adapt a pre-trained model to unseen target domains by optimizing label-free objectives during the inference phase \cite{qi2025advancing,tian2024test}. Recent methods like EcoTTA \cite{song2023ecotta}, which proposes inserting lightweight learnable modules into frozen backbones to prevent catastrophic forgetting and reduce computational overhead . In the context of vision-language models, INR-st \cite{kim2024controllable} optimizes learnable text prompts on the fly for zero-shot generalization. However, restricting updates solely to explicit prompt mechanisms fails to deeply calibrate the visual feature space. Furthermore, existing TTA paradigms face significant challenges in anomaly detection. Specifically, per-image tuning methods like MEMO \cite{zhang2022memo} adapt the model by iteratively optimizing on each single test image. However, this process incurs severe inference latency. Prediction-guided methods such as CTPT \cite{wang2025ctpt} and Active TTA \cite{zhao2026active} rely on self-generated pseudo-labels to optimize the network. \revision{Yet, incorrect pseudo-labels easily propagate false positives or negatives into the refined masks, leading to severe error accumulation.} TTT-MAE \cite{gandelsman2022test} avoid pseudo-labels for optimizing. However, they target generic pixel reconstruction and cannot separately optimize normal and abnormal regions, inherently lacking fine-grained anomaly awareness. \revision{Meanwhile, a concurrent work CostFilter‑AD \cite{zhang2025costfilter} also addresses the matching noise problem in anomaly detection, but from a post‑processing perspective by filtering the matching cost volume with a learnable network.} In contrast, our AnoCalib overcomes these limitations through a label-free cold-start self-bootstrapping strategy. By synthesizing pseudo-anomalies to optimize lightweight adapters, our method achieves efficient Test-Time Adaptation using only a small batch of unlabeled test samples. Crucially, this approach establishes robust anomaly awareness without being overly dependent on the quality of pseudo-labels, effectively bypassing the need for substantial target-domain statistics or expensive per-image latency.}
\begin{figure*}[!t]
    \centering
    \includegraphics[width=\textwidth]{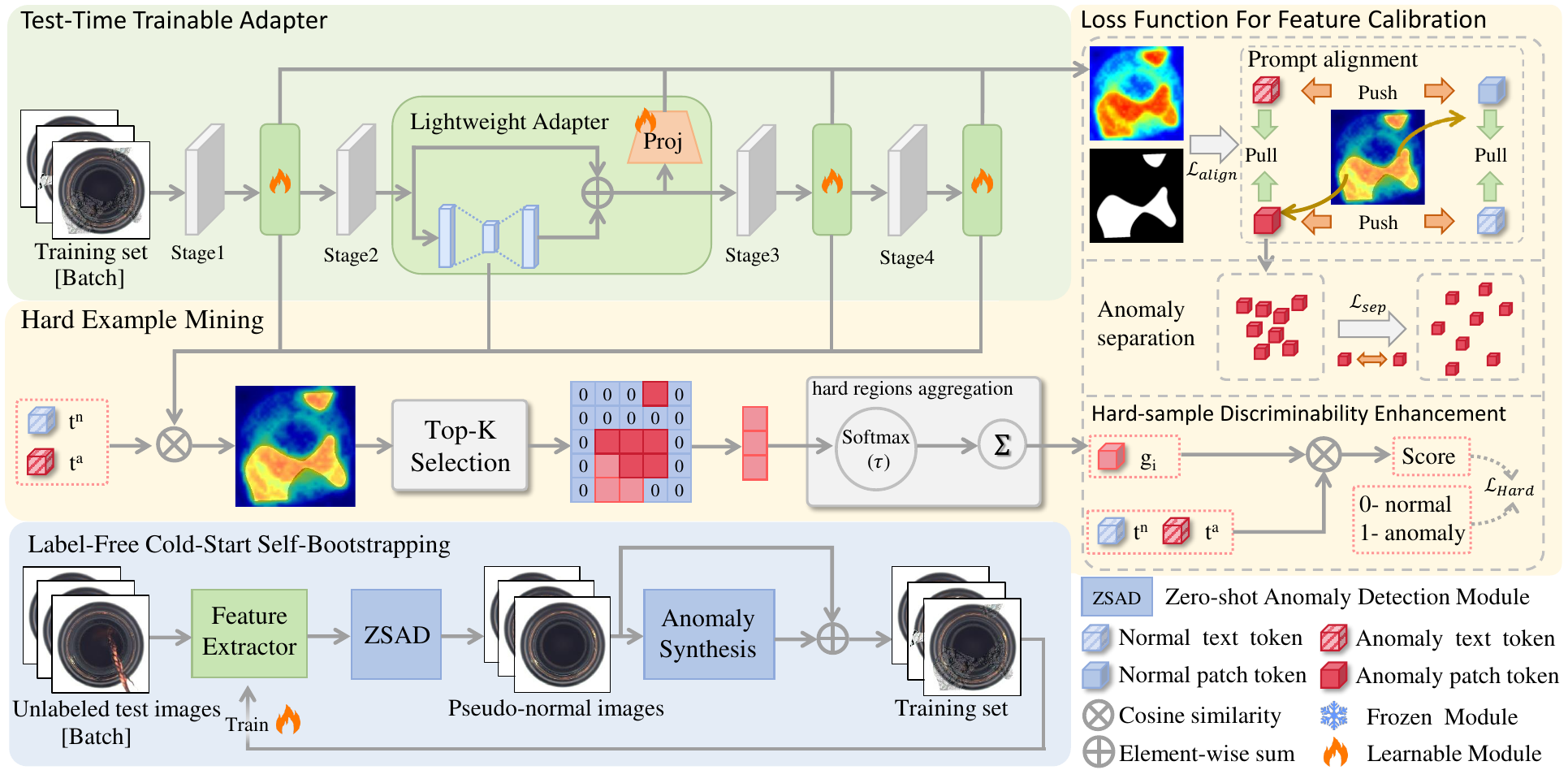}
\caption{\revision{Overview of AnoCalib. It consists of three main parts. (i) (green) Test-Time Trainable Adapter, which inserts lightweight adapters into the frozen VFM to extract calibrated features. (ii) (yellow) Loss Function for Feature Calibration, which optimizes a unified discriminative feature space via prompt alignment, anomaly separation, and hard-sample old-Start Self-Bootstrapping, which synthesizes pseudo-anomalies from automatically selected pseudo-normal images to drive efficient test-time adaptation.}}
    \label{fig:pipeline}
\end{figure*}

%% file: sec/3_Method_v3.tex
\section{Method}

\subsection{Preliminaries and Overview}
\label{sec:preliminaries}
\xf{
Given a set of unlabeled test images from the same production line denoted by \revision{$\mathcal{I}= \{I_i\}_{i=1}^U$,}
existing ZSAD methods, e.g., \cite{zhouanomalyclip,li2024musc,cao2025adaclip,fang2025af},
first extract dense visual features using a pre-trained feature extractor,
e.g., CLIP \cite{radford2021learning}.
For each image \revision{$I_i$}, we define its patch tokens as $F_i\in \mathbb{R}^{M\times C}$, where $M$ is the number of patches and $C$ is the image feature dimension.
Based on these patch tokens, different ZSAD paradigms design different scoring functions to produce a patch-wise \revision{anomaly score vector} $A_i\in \mathbb{R}^{\revision{M\times 1}}$, which is then reshaped or upsampled to the \revision{original image resolution.}}

\xf{
\textbf{Paradigm I: Methods based on Image-Text Alignment}.
These methods exploit CLIP's cross-modal alignment ability to measure whether each image patch is more consistent with abnormal or normal textual concepts.
Given the patch tokens $F_i$ of image $I_i$, the patch-wise anomaly score is computed as:
\begin{equation}
    {A}_{i} =  \frac{\exp(\cos({F}_{i}, {t}^\textbf{{a}})  )}{\exp(\cos({F}_{i}, {t}^\textbf{{n}})) + \exp(\cos({F}_{i}, {t}^\textbf{{a}}))} ,
    \label{Eq:clip}
\end{equation}
where $\cos(\cdot, \cdot)$ denotes the cosine similarity along the feature dimension. ${t}^\textbf{{a}}\in \mathbb{R}^{1\times C^{T}}$ and ${t}^\textbf{{n}}\in \mathbb{R}^{1\times C^{T}}$ denote the text embeddings of abnormal and normal prompts, where $C^{T}$ is the text
feature dimension. A higher value of $A_i$ indicates that the corresponding patch is more aligned with abnormal semantics than with normal ones.

\textbf{Paradigm II: Methods based on Cross-Image Region Discrepancy.}
These methods do not rely on text prompts,
\revision{but instead detect anomalies by comparing each patch token with patch tokens from other unlabeled test images.}
The key assumption is that normal regions usually have similar counterparts across images from the same production line,
while abnormal regions are more isolated.
Accordingly, the anomaly map of image $A_i$ is computed as:
\begin{equation}
[A_i]_m = 1 - \max_{j \neq i} \max_{k \in \{1,\dots,M\}} {\cos}\bigl([F_i]_m,\,[F_j]_k\bigr),
\label{Eq:MuSc}
\end{equation}
where $[F_i]_m \in \mathbb{R}^{C}$ denotes the $m$-th patch token of image $I_i$. A larger score indicates that the patch cannot find a sufficiently similar region in other test images, and is therefore more likely to be abnormal.
}


\xf{
\textbf{Overview.}
\revision{Since VFMs are primarily optimized for semantic recognition of common object categories, 
$F_i$ may lack the inherent capability to perceive and represent the wide variety of visual anomalies
existing in industrial scenarios,
As a result, the image-text similarities in Eq.~\eqref{Eq:clip} are unreliable around the normal-anomaly boundary, leading to unstable anomaly maps.}
Similarly, the patch similarities in Eq.~\eqref{Eq:MuSc} are also unreliable,
causing inaccurate anomaly scores for MuSc-like methods.
In both cases, the root cause is the same:
the feature space does not provide sufficiently discriminative representations for separating subtle anomalies from hard normal regions.

\revision{To address this issue, we propose Anomaly-aware Feature Calibration (AnoCalib),
which improves ZSAD by adapting the feature space itself.
Specifically, we first propose a Test-Time Trainable Adapter for VFMs by inserting lightweight adapters into the VFM backbone (see Sec. \ref{sec:adapter}),
making patch tokens $F_i$ learnable at test time.
We then introduce a loss function for feature calibration to calibrate the adapters (see Sec. \ref{sec:optimization}),
forcing the VFM to produce features that are more reliable for both image-text alignment and cross-image discrepancy based ZSAD paradigms.
Finally, we design a label-free cold-start self-bootstrapping strategy (see Sec. \ref{sec:coldstart}) to drive the whole framework under the zero-shot setting.}}

\subsection{\revision{Test‑Time Trainable Adapter for VFMs.}}
\label{sec:adapter}

\xf{As mentioned in the last section,
both CLIP-based and MuSc-like ZSAD methods operate on the off-the-shelf patch tokens $F_i$ extracted from a pre-trained VFM.
AnoCalib keeps their backend scoring module unchanged and instead improves the feature itself.
\revision{The core idea is to insert the lightweight, test-time-trainable adapter into the VFM and replace the original patch tokens
that are more discriminative for anomaly detection.}

Specifically,  let $F_i^{l} \in \mathbb{R}^{M \times C}\,(l\in[1,L])$ denote the patch tokens at the $l$-th selected stage,
and for each stage, we use a lightweight two-layer adapter to first map the visual tokens into a shared text-aligned space by projection $W_1^{l} \in \mathbb{R}^{C \times C^T}$ and then project them back to the original visual space by $W_2^{l} \in \mathbb{R}^{C^T \times C}$:
\begin{equation}
U_i^{l} = \mathtt{LeakyReLU} \left(F_i^{l} W_1^{l}\right), 
\qquad
R_i^{l} = U_i^{l} W_2^{l},
\label{eq:adapter}
\end{equation}
where $U_i^{l} \in \mathbb{R}^{M \times C^T}$ and $R_i^{l} \in \mathbb{R}^{M \times C}$,
$C^T$ is the shared text-feature dimension.
Here, $U_i^{l}$ serves as a text-aligned intermediate representation for the \revision{feature calibration} introduced in Sec.~\ref{sec:optimization},
while $R_i^{l}$ is used to refine the original visual tokens.
The calibrated output $\tilde{F}_i^{l} \in \mathbb{R}^{M \times C}$ of stage $l$ is then obtained by a residual update:
\begin{equation}
\tilde{F}_i^{l} = F_i^{l} + \lambda R_i^{l},
\label{eq:adapter_residual}
\end{equation}
where $\lambda$ is a scalar hyper-parameter controlling the strength of the calibration. 
This residual design preserves the general visual prior of the pre-trained VFM while injecting anomaly-specific cues with minimal disturbance.

After each selected stage, we project the calibrated tokens into the shared feature space used by the downstream ZSAD backend:
\begin{equation}
\hat{F}_i^{l} = \tilde{F}_i^{l} W_{\mathrm{proj}},
\label{eq:final_feature}
\end{equation}
where $\hat{F}_i^{l} \in \mathbb{R}^{M \times C^T}$ denotes the calibrated patch tokens of the $l$-th stage and $W_{\mathrm{proj}} \in \mathbb{R}^{C \times C^T}$ is a learnable projection matrix.
If the output dimension of the last stage already matches $C^T$, $W_{\mathrm{proj}}$ is simply an identity mapping.

During adaptation, we freeze the original VFM parameters and update only the adapter parameters $\{W_1^{l}, W_2^{l}\}_{l=1}^{L}$ and $W_{\mathrm{proj}}$.
In this way,
AnoCalib remains lightweight and plug-and-play.
Once $\hat{F}_i^{l}$ is obtained,
it can directly replace $F_i$ in Sec.~\ref{sec:preliminaries} for both ZSAD paradigms. For example, for image-text alignment-based methods, the anomaly score becomes:
\begin{equation}
A_i = \sum\nolimits_{l\in[1,L]}(\cos(\hat{F}_i^{l}, t^\mathbf{a}) - \cos(\hat{F}_i^{l}, t^\mathbf{n})),
\label{eq:clip_calibrated}
\end{equation}
where $t^\mathbf{a}$ and $t^\mathbf{n}$ are the abnormal and normal text embeddings, respectively. Therefore, AnoCalib improves anomaly detection by calibrating the feature extractor itself, without changing the downstream scoring modules.
}

\subsection{\revision{Loss Function for Feature Calibration}}
\label{sec:optimization}
\xf{

Once the stage-wise calibrated features $\hat{F}_i^{l}$ are obtained, we fuse them across all selected stages as:
\begin{equation}
\bar{F}_i = \sum_{l\in[1,L]} \hat{F}_i^{l} ,
\label{eq:fused_feature}
\end{equation}
We then optimize \revision{$\bar{F}_i\in \mathbb{R}^{M \times C^T}$ to calibrate the features, establishing a reliable space for both for both CLIP-based and MuSc-like ZSAD paradigms.}

To this end, we introduce three complementary objectives: (i) \textit{prompt alignment}, (ii) \textit{anomaly separation}, and (iii) \revision{\textit{hard-sample discriminability enhancement}.}
The required patch-level and image-level supervision is provided by the synthetic calibration set constructed in Sec.~\ref{sec:coldstart}.
All visual and text features are $\ell_2$-normalized before similarity computation.

\noindent\textbf{(i) \revision{Loss Function for prompt alignment.}}
To remain compatible with CLIP-based ZSAD methods, we first align each patch token with the corresponding normal or abnormal text concept. Specifically, we compute the patch-wise anomaly logits $P_{i}\in \mathbb{R}^{M\times1}$ as:

\begin{equation}
    P_{i} =  \frac{\exp(\cos(\overline{F}_{i}, t^\textbf{{a}}) )}{\exp(\cos(\overline{F}_{i}, t^\textbf{{n}}) ) + \exp(\cos(\overline{F}_{i}, t^\textbf{{a}}) ) },
\label{eq:patch_logit}
\end{equation}
where $ \cos(\bar{F}_i, t)$ denotes the row-wise cosine similarity between each patch token in $\bar{F}_i$ and the text embedding $t$. We then supervise $P_i$ with Dice loss and Focal loss:
\begin{equation}
\mathcal{L}_{\text{align}} = \mathcal{L}_{\text{Dice}}(P_i, Y_i) + \mathcal{L}_{\text{Focal}}(P_i, Y_i).
\label{eq:l_align}
\end{equation}
where \revision{$Y_i\in\mathbb{R}^{M\times1}$ denotes the patch-level anomaly mask} of image $I_i$, which is obtained in Sec. \ref{sec:coldstart}.
As shown in Fig.~\ref{fig:Tsne}(f), this objective binds normal and abnormal regions to their corresponding text semantics, making the calibrated feature space more \revision{discriminative.}

\begin{figure}[!t]
    \centering
    \hspace*{-0.1cm}
    \includegraphics[width=0.9\textwidth]{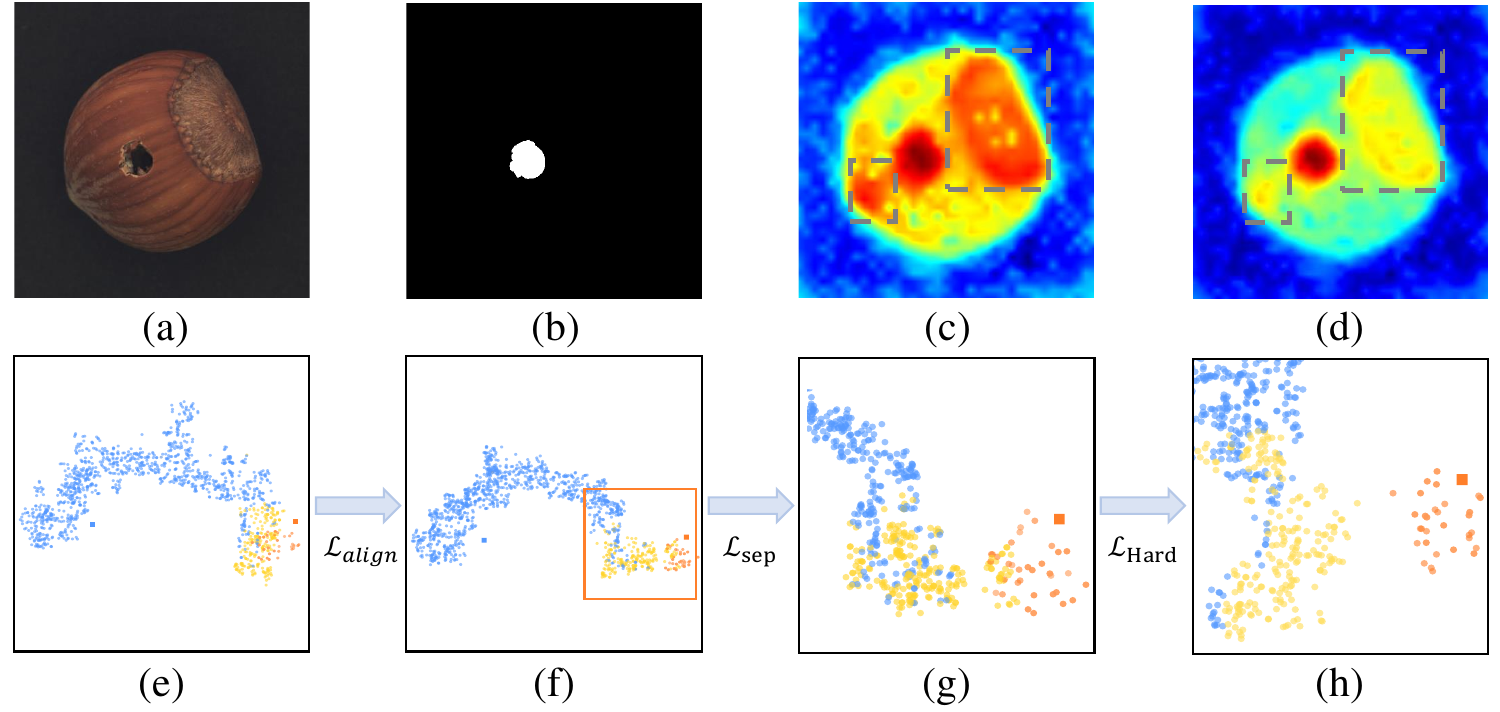}  
    \caption{(a) Input image. (b) Ground-truth mask. (c) Anomaly map from an existing ZSAD method, grey dashed boxes mark confused regions. (d) Anomaly map from the ZSAD method after \revision{feature calibration}. (e) The t‑SNE of patch features from (a). (f) The t‑SNE of patch features optimized with $\mathcal{L}_{\text{align}}$. (g) Local t-SNE of patch features after adding $\mathcal{L}_{\text{sep}}$. (h) Local t-SNE of patch features after adding $\mathcal{L}_{\text{hard}}$.   }
    \label{fig:Tsne}
\end{figure}

\noindent\textbf{(ii) \revision {Loss function for Anomaly separation.}}
Although Eq.~\eqref{eq:l_align} separates normal and abnormal regions, it does not explicitly prevent different anomalies from collapsing into a single cluster. 
This is undesirable for MuSc-like methods, whose scoring depends on the diversity of abnormal regions in feature space. To preserve anomaly diversity, we explicitly push abnormal patch features away from each other.
Let $q_u \in \mathbb{R}^{M \times C^{T}}$ and $q_v \in \mathbb{R}^{M \times C^{T}}$ denote the abnormal patch features in a batch during training, the anomaly separation loss is defined as:
\begin{equation}
\mathcal{L}_{\text{sep}} =
\frac{1}{N_a(N_a-1)}
\sum_{u \neq v} \cos(q_u, q_v),
\label{eq:l_sep}
\end{equation}
where $N_a$ is the number of abnormal patches in the batch.
\revision{Eq.(10)} is minimized to reduce the similarity among abnormal patches. Fig.~\ref{fig:Tsne}(g) shows that, different anomaly patterns remain distinguishable instead of being collapsed into an indistinguishable abnormal prototype by this way.

\noindent\textbf{(iii) \revision{Loss function for enhancing hard-sample discriminability.}}
To further sharpen the boundary between hard normal regions and subtle anomalies, we mine the most confusing patches from each image,
and impose additional supervision on them. 
The intuition is straightforward,  \textit{for a normal image, the hardest regions are those normal patches that look most abnormal; for an abnormal image, the hardest regions are those abnormal patches that look most normal}.
Specifically, \revision{during the training process, for each training image $I_i$,} we mine hard-sample based on patch-wise anomaly logits $s_i$. We select anomaly training patches with the lowest anomaly scores as hard anomalies, and normal training patches with the highest anomaly scores as hard normals. By aggregating these two sets, we obtain the hard-sample set $\Omega_i = \{\bar{f}_{i,1},...,\bar{f}_{i,k}\}$, where \revision{$k$} is the number of the hard patches.

We then define temperature-controlled soft weighting $\alpha_{i,m}$ of the $m$-the patch of image $I_i$ as follows,  
\begin{equation}
\alpha_{i,m} =
\frac{\exp(w_{i,m}/\tau_{agg})}
{\sum_{j=1}^{k} \exp(w_{i,j}/\tau_{agg})}
\label{eq:hard_weight}
\end{equation}
where $w_{i,m} = s_{i,m}$ if $y^{\textbf{a}}_{i,m}=0$, and $w_{i,m} = -s_{i,m}$ if $y^{\textbf{a}}_{i,m}=1$,
$y^{\textbf{a}}_{i,m}$ is the lable of the $m$-the patch of image $I_i$, which is defined in Sec. 3.4.
$\tau_{agg}$ is a temperature hyper-parameter that modulates the sharpness of the weight distribution.
A smaller $\tau_{agg}$ forces the aggregation to focus more heavily on the most ambiguous representations, preventing the image-level feature from being diluted by less challenging regions. Then the aggregated hard-region feature is,
\begin{equation}
g_i = \sum_{m=1}^{k} \alpha_{i,m} \, \bar{f}_{i,m}
\label{eq:hard_agg}
\end{equation}
Finally, we classify \revision{$g_i \in \mathbb{R}^{ 1\times C^T}$} against the normal/abnormal text embeddings:
\begin{equation}
z_i =
\begin{bmatrix}
 \cos(g_i, t^\mathbf{n})\\
 \cos(g_i, t^\mathbf{a})
\end{bmatrix},
\qquad
\mathcal{L}_{\text{hard}} = \mathcal{L}_{\text{CE}}(z_i, y_i).
\label{eq:l_hard}
\end{equation}
As shown in Fig.~\ref{fig:Tsne}(h), this objective explicitly improves the discriminability of confusing normal patterns and weak abnormal regions.

The overall \revision{loss function for feature calibration} is
\begin{equation}
\mathcal{L}_{\text{rep}}
=
\mathcal{L}_{\text{align}}
+
\beta \mathcal{L}_{\text{sep}}
+
\mathcal{L}_{\text{hard}},
\label{eq:l_total_rep}
\end{equation}
where $\beta$ balances anomaly separation. 
$\mathcal{L}_{\text{align}}$ makes the features compatible with image-text alignment-based ZSAD methods, $\mathcal{L}_{\text{sep}}$ preserves anomaly diversity for MuSc-like methods, and $\mathcal{L}_{\text{hard}}$ further sharpens the boundary between subtle anomalies and hard normal regions. Together, they yield a unified feature space that benefits both ZSAD paradigms.
}

\xf{
\subsection{Label-Free Cold-Start Self-Bootstrapping}
\label{sec:coldstart}
The \revision{feature calibration} in Sec.~\ref{sec:optimization} require patch-level supervision, which is unavailable under the zero-shot setting.
To address this issue, we construct a \emph{label-free cold-start self-bootstrapping} (LCS) directly from unlabeled test images.
\tyma{Specifically, let $\mathcal{I}=\{I_i\}_{i=1}^{N}$ denote the unlabeled test set collected from a single product category. At the beginning of testing, we randomly sample a proportion \revision{1/$s_{warm}$} of the images in $\mathcal{I}$ to form a warm-up subset $\mathcal{I}_{warm}$. Subsequently, we input $\mathcal{I}_{\text{warm}}$ into the \revision{LCS} to fine-tune the VFM.}
As shown in latencylatency,
\revision{LCS} consists of three steps:
\textit{(i) online pseudo-normal image selection,
(ii) pseudo-anomaly synthesis,
and (iii) fast cold-start adaptation.}

\noindent\textbf{(i) Online pseudo-normal image selection.}
\tyma{We first apply a ZSAD backend to produce the warm-up subset $\mathcal{I}_{\text{warm}}$. For each image $I_i \in \mathcal{I}_{\text{warm}}$, the backend produces a patch-wise anomaly score vector $A_i \in \mathbb{R}^{M\times 1}$ and its corresponding image-level anomaly score \revision{$\rho_i$}:}
\begin{equation}
\rho_i = \mathcal{G}(A_i),
\label{eq:image_score}
\end{equation}
where $\mathcal{G}(\cdot)$ is the image-level scoring rule of the chosen ZSAD method.
We then select the \revision{$b^{\textbf{n}}$} images with the lowest anomaly scores as the pseudo-normal set \revision{$\mathcal{I}^{\textbf{n}} = \{I^{\textbf{n}}_{1},...,I^{\textbf{n}}_{b^{\textbf{n}}}\}$}.
Since these images are ranked as the least abnormal by the original ZSAD model,
they \revision{provide likely pseudo-normal candidates} for calibration without requiring any manual annotation.

\noindent\textbf{(ii) Pseudo-anomaly synthesis.}
For each pseudo-normal image $I_j^\mathbf{n} \in \mathcal{I}^{\textbf{n}}$, \revision{we generate $b^{\textbf{a}}$ pseudo-anomaly images $\mathcal{I}^{\textbf{a}} = \{I^{\textbf{a}}_{1},...,I^{\textbf{a}}_{b^{\textbf{a}}}\}$
and its corresponding pixel-level anomaly mask $\textbf{Y}=\{\hat{y}^{\textbf{a}}_{1},..., \hat{y}^{\textbf{a}}_{b^{\textbf{a}}}\}$ following the anomaly synthesis method proposed in DRAEM \cite{zavrtanik2021draem}}}.
 We further convert each $\hat{y}^{\textbf{a}}_{b} \in \textbf{Y}$ into the patch-level mask $y^{\textbf{a}}_b \in (0,1)^{M \times 1}$ by using the resizing and reshape operation,
 and form the patch-level mask set $ Y = \{y^{\textbf{a}}_{1},..., y^{\textbf{a}}_{b^{\textbf{a}}}  \} $,
which is used for supervision in Sec.~\ref{sec:optimization}.

Consequently, the resulting training set $\mathcal{D}_{\text{calib}}$ for feature calibration is formed as follows,
\begin{equation}
\mathcal{D}_{\text{calib}}
=
\underbrace{\{(I_1^\mathbf{n}, Y_{1}=\mathbf{0}),.., (I^{\mathbf{n}}_{b^\mathbf{n}}, Y_{j}=\mathbf{0})\}}_{\text{pseudo-normal samples}}
\;\cup\;
\underbrace{\{(I^{\textbf{a}}_{1}, Y_{1}),..., (I^{\textbf{a}}_{(b^\mathbf{n} \times b^\mathbf{a})}, Y_{(b^\mathbf{n} \times b^\mathbf{a})}) \}}_{\text{pseudo-abnormal samples}},
\label{eq:calibration_set}
\end{equation}
where each sample consists of an input image and a patch-level anomaly mask.

\noindent\textbf{(iii) Fast cold-start adaptation.}
We then use $\mathcal{D}_{\text{calib}}$ to optimize the adapter parameters with the \revision{loss function for feature calibration} in Eq.~\eqref{eq:l_total_rep}. Concretely, we freeze the original VFM and update only the inserted adapters:
\begin{equation}
\phi \leftarrow \phi - \eta \nabla_{\phi}
\frac{1}{|\mathcal{D}_{\text{calib}}|}
\sum_{(I,Y)\in\mathcal{D}_{\text{calib}}}
\mathcal{L}_{\text{rep}}(I,Y),
\label{eq:bootstrap_update}
\end{equation}
where $\phi$ denotes all learnable adapter parameters and $\eta$ is the learning rate. 

This self-bootstrapping strategy is fully compatible with different ZSAD paradigms. It solely requires the original backend to rank the unlabeled test images by their anomaly scores, and then uses the constructed calibration set to adapt the feature extractor. After this short cold-start phase, the calibrated features are used for all subsequent test images under the same downstream scoring rules as in Sec.~\ref{sec:preliminaries}.

%% file: sec/4_Experiments.tex
\section{Experiments}
\tyma{\subsection{Experimental Settings}

\noindent
\textbf{Implementation Details.}
In this paper, we use the ViT-L/14-336 pre-trained by OpenCLIP \cite{radford2021learning} as our feature extractor. It contains 24 layers, which are divided into 4 stages. Each stage is composed of 6 layers. All input images are resized to $518 \times 518$ resolution before being fed into the model.
For the text features, we explicitly utilize the pre-trained text features specific to each CLIP-based ZSAD method. 
\revision{ Since MuSc \cite{li2024musc} lacks a text modality, we incorporate pre-trained text embeddings from AnomalyCLIP \cite{zhouanomalyclip} into it during adaptation.}
Finally, lightweight adapters are integrated into the feature extractor and fine-tuned using the Adam optimizer \cite{arxiv2014adam} with a learning rate of $0.0005$ for $5$ epochs. \revision{On a standard NVIDIA RTX 3090 GPU, one epoch of the fine-tuning takes approximately 9.87 seconds.}
 
The following hyperparameters are used in our experiments by default. 
The fusion ratio $\lambda$ of the adapter feature is set to 0.1.
\revision{The number of mined hard patches $k$ is set to 2\% of the total number of patches in an image, this ratio empirically balances the focus on truly hard samples against the statistical stability of the extracted features.} 
The temperature hyperparameter \revision{$\tau_{agg} = 0.1$.}
The weight $\beta$ of our anomaly separation loss is set to $0.2$.
The number of image selection \revision{$s_{warm}=3$} to ensure both efficiency and sufficient adaptation.
The count of pseudo-normal image set \revision{$b^n=5$}, while the number of pseudo-abnormal images generated by each pseudo-normal image \revision{$b^a$} is set to $5$.
During inference, the fine-tuned feature extractor is applied to zero-shot anomaly detection methods, primarily the cross-modal similarity-based AnomalyCLIP \cite{zhouanomalyclip}, VCP-CLIP \cite{qu2024vcp}, and the relationship-based MuSc \cite{li2024musc}.

\noindent
\textbf{Datasets.}
We conduct experiments on MVTec-AD \cite{bergmann2019mvtec} and VisA \cite{zou2022spot}.
MVTec AD dataset comprises 15 categories (10 objects and 5 textures) with 73 distinct anomaly types, which provides a comprehensive benchmark for generalization.
The VisA dataset comprises 12 object categories, which contain a high proportion of subtle and small-scale anomalies that are particularly difficult to detect.

\noindent
\textbf{Evaluation Metrics.}
Based on established evaluation protocols, we evaluate image-level performance using the Area Under the Receiver Operating Characteristic Curve (AUROC), Average Precision (AP), and maximum F1-score (F1 max).
For pixel-level evaluation, we additionally report the Area Under the Per-Region-Overlap curve (AUPRO) \cite{bergmann2019mvtec}.

\noindent
\textbf{Baselines.} To comprehensively evaluate our approach, we select representative ZSAD methods,
namely, MuSc~\cite{li2024musc}, AnomalyCLIP~\cite{zhouanomalyclip}, AdaptCLIP~\cite{gao2026adaptclip}, and VCP-CLIP~\cite{qu2024vcp}, \revision{AnomalyVFM \cite{fuvcka2026anomalyvfm}, VisualAD \cite{hou2026visualad}},
and integrate AnoCalib into them for direct comparison. 
Furthermore, we also compare our results against several recent state-of-the-art ZSAD methods, including AdaCLIP~\cite{cao2025adaclip}, AA-CLIP~\cite{ma2025aa}, Bayes-PFL~\cite{qu2025bayesian}, FAPromot~\cite{zhu2025fine}, and AF-CLIP~\cite{fang2025af}. For a fair comparison, unreported metrics in the original papers are reproduced under identical experimental settings.}

\begin{table*}[t]
\centering
\small
\setlength{\tabcolsep}{12pt} 
\caption{Quantitative comparisons on the MVTec AD and VisA datasets. We evaluate the integration of our proposed method (denoted as +Ours) with state-of-the-art zero-shot baselines. The asterisk ($^\ast$) indicates the MuSc baseline re-evaluated under the warm-up sampling setting of $s=3$. Bold indicates the best performance. All metrics are in \%.}
\resizebox{1.0\linewidth}{!}{
\begin{tabular}{@{}c@{\hspace{12pt}}l@{}c @{}c@{\hspace{12pt}}cc@{\hspace{12pt}}c @{\hspace{2pt}}c@{\hspace{12pt}}cc@{\hspace{16pt}}c}
\toprule
\multirow{2}{*}{\textbf{Dataset}} & \multirow{2}{*}{\textbf{Method}} & \multirow{2}{*}{\textbf{Ref \& Year}} & \multicolumn{4}{c}{\textbf{Pixel-level (\%)}} & \multicolumn{3}{c}{\textbf{Image-level (\%)}}\\
\cmidrule(lr){4-7} \cmidrule(l){8-10}
& & & \textbf{AUROC} & \textbf{F1} & \textbf{AP} & \textbf{AUPRO} & \textbf{AUROC} & \textbf{F1} & \textbf{AP} \\
\midrule
\multirow{18}{*}{\rotatebox{90}{MVTec AD \cite{bergmann2019mvtec}}}
& AdaCLIP \cite{cao2025adaclip} & ECCV'24 & 88.7 & 43.4 & 41.6 & - & 89.2 & 90.6 & 95.7 \\
& AA-CLIP \cite{ma2025aa} & CVPR'25 & 91.9 & 46.6 & 45.3 & 87.9 & 90.5 & 91.3 & 95.4 \\
& Bayes-PFL \cite{qu2025bayesian} & CVPR'25 & 91.8 & - & 48.3 & 87.4 & 92.3 & 93.1 & 96.7 \\
& AF-CLIP \cite{fang2025af} & MM'25 & 92.3 & - & - & 85.7 & 92.9 & - & 96.8 \\
& FAPrompt \cite{zhu2025fine} & ICCV'25 & 90.6 & - & - & 83.3 & 91.9 & - & 95.7 \\
\cmidrule(l){2-10}
& MuSc \cite{li2024musc} & ICLR'24 & 97.3 & 62.6 & 62.7 & 93.8 & 97.8 & 97.5 & 99.1 \\
& MuSc$^\ast$ \cite{li2024musc} & ICLR'24 & 97.1 & 61.8 & 62.0 & 93.3 & 97.4 & 97.1 & 98.9 \\
& MuSc$^\ast$+Ours& - & 98.1\gain{1.0} & 66.2\gain{4.4} & 68.6\gain{6.6} & 94.7\gain{1.4} & 98.4\gain{1.0} & 97.6\gain{0.5} & 99.4\gain{0.5} \\
& AnomalyCLIP \cite{zhouanomalyclip}& ICLR'24 & 91.1 & 39.1 & 34.5 & 81.4 & 91.5 & 92.7 & 96.2 \\
& AnomalyCLIP+Ours& - & 96.5\gain{5.4} & 62.0\gain{22.9} & 64.5\gain{30.0} & 92.4\gain{11.0} & 96.9\gain{5.4} & 96.0\gain{3.3} & 98.5\gain{2.3} \\
& AdaptCLIP \cite{gao2026adaptclip}  & AAAI'26 & 90.9 & 43.2 & 38.3 & 83.5 & 93.5 & 93.7 & 96.7 \\
& AdaptCLIP+Ours &- & 96.5\gain{5.6} & 61.9\gain{18.7} & 64.3\gain{26.0} & 92.5\gain{9.0} & 96.8\gain{3.3} & 96.2\gain{2.5} & 98.4\gain{1.7} \\
& VCP-CLIP \cite{qu2024vcp} & ECCV'24 & 92.0 & 49.4 & 49.1 & 87.3 & 92.1 & 91.7 & 95.5 \\
& VCP-CLIP+Ours  & - & 96.7\gain{4.7} & 62.1\gain{12.7} & 64.5\gain{15.4} & 92.9\gain{5.6} & 97.0\gain{4.9} & 96.1\gain{4.4} & 98.6\gain{3.1} \\
& \revision{AnomalyVFM \cite{fuvcka2026anomalyvfm}}& CVPR'26 & 93.4 &41.7 & - & - & 90.2 & 83.4 & -  \\
& \revision{AnomalyVFM+Ours} & - & 96.6\gain{3.2} & 55.9\gain{14.2} & - & - & 91.3\gain{1.1} & 93.5\gain{10.1} & - \\
& \revision{VisualAD \cite{hou2026visualad}}& CVPR'26 & 91.3 &47.4 & 45.4 & 88.6 & 90.1 & 92.4 & 94.8 \\
& \revision{VisualAD+Ours} & - & 96.5\gain{5.2} & 61.3\gain{13.9} & 63.8\gain{15.4} & 92.3\gain{3.7} & 97.0\gain{6.9} & 96.2\gain{3.8} & 98.5\gain{3.7} \\
\midrule
\multirow{18}{*}{\rotatebox{90}{VisA \cite{zou2022spot}} }
& AdaCLIP \cite{cao2025adaclip} & ECCV'24 & 95.5 & 37.7 & 31.5 & - & 85.8 & 83.1 & 88.8 \\
& AA-CLIP \cite{ma2025aa} & CVPR'25 & 95.5 & - & - & 83.0 & 84.6 & - & 82.2 \\
& Bayes-PFL \cite{qu2025bayesian} & CVPR'25 & 95.6 & - & 29.8 & 88.9 & 87.0 & 84.1 & 89.2 \\
& AF-CLIP \cite{fang2025af} & MM'25 & 96.2 & - & - & 88.7 & 88.5 & - & 90.0 \\
& FAPrompt \cite{zhu2025fine} & ICCV'25 & 95.9 & - & - & 87.7 & 84.6 & - & 86.8 \\
\cmidrule(l){2-10}
& MuSc \cite {li2024musc} & ICLR'24 & 98.8 & 48.8 & 45.1 & 92.7 & 92.8 & 89.5 & 93.5 \\
& MuSc$^\ast$ \cite{li2024musc} & ICLR'24 & 98.7 & 48.8 & 45.0 & 92.2 & 92.5 & 88.8 & 93.4 \\
& MuSc$^\ast$+Ours& - & 98.8\gain{0.1} & 51.7\gain{2.9} & 47.4\gain{2.4} & 93.1\gain{0.9} & 93.1\gain{0.6} & 89.1\gain{0.3} & 93.7\gain{0.3} \\
& AnomalyCLIP \cite{zhouanomalyclip} & ICLR'24 & 95.5 & 28.3 & 21.3 & 86.8 & 82.1 & 80.7 & 85.4 \\
& AnomalyCLIP+Ours& - & 96.6\gain{1.1} & 42.0\gain{13.7} & 35.1\gain{13.8} & 90.8\gain{4.0} & 87.0\gain{4.9} & 84.4\gain{3.7} & 88.2\gain{2.8} \\
& AdaptCLIP \cite{gao2026adaptclip}  & AAAI'26 & 95.7 & 32.6 & 26.1 & 87.9 & 84.8 & 83.0 & 87.6 \\
& AdaptCLIP+Ours  & - & 96.4\gain{0.7} & 41.5\gain{8.9} & 34.8\gain{8.7} & 90.6\gain{2.7} & 87.2\gain{2.4} & 84.8\gain{1.8} & 89.0\gain{1.4} \\
& VCP-CLIP \cite{qu2024vcp} & ECCV'24 & 95.7 & 34.7 & 31.0 & 90.7 & 83.8 & 81.5 & 87.3 \\
& VCP-CLIP+Ours  & - & 97.0\gain{1.3} & 43.2\gain{8.5} & 36.2\gain{5.2} & 91.3\gain{0.6} & 87.9\gain{4.1} & 84.4\gain{2.9} & 89.3\gain{2.0} \\
& \revision{AnomalyVFM \cite{fuvcka2026anomalyvfm}}& CVPR'26 & 94.6 &29.3 & - & - & 89.1 & 67.6 & -  \\
& \revision{AnomalyVFM+Ours} & - & 98.6\gain{4.0} & 47.5\gain{18.2} & - & - & 88.5 & 86.4\gain{18.8} & - \\
& \revision{VisualAD \cite{hou2026visualad}}& CVPR'26 & 95.3 &35.2 & 29.9 & 88.2 & 83.1 & 81.4 & 86.8  \\
&\revision{VisualAD+Ours} & - & 97.3\gain{2.0} & 43.4\gain{8.2} & 36.7\gain{6.8} & 91.9\gain{3.7} & 87.9\gain{4.8} & 84.6\gain{3.2} & 89.3\gain{2.5} \\
\bottomrule
\end{tabular}}

\label{tab:results}
\vspace{-0.5em}
\end{table*}
\subsection{Quantitative Results}

\begin{figure*}[!t]
    \centering
    \vspace{-0.6cm}
    \includegraphics[width=1\textwidth]{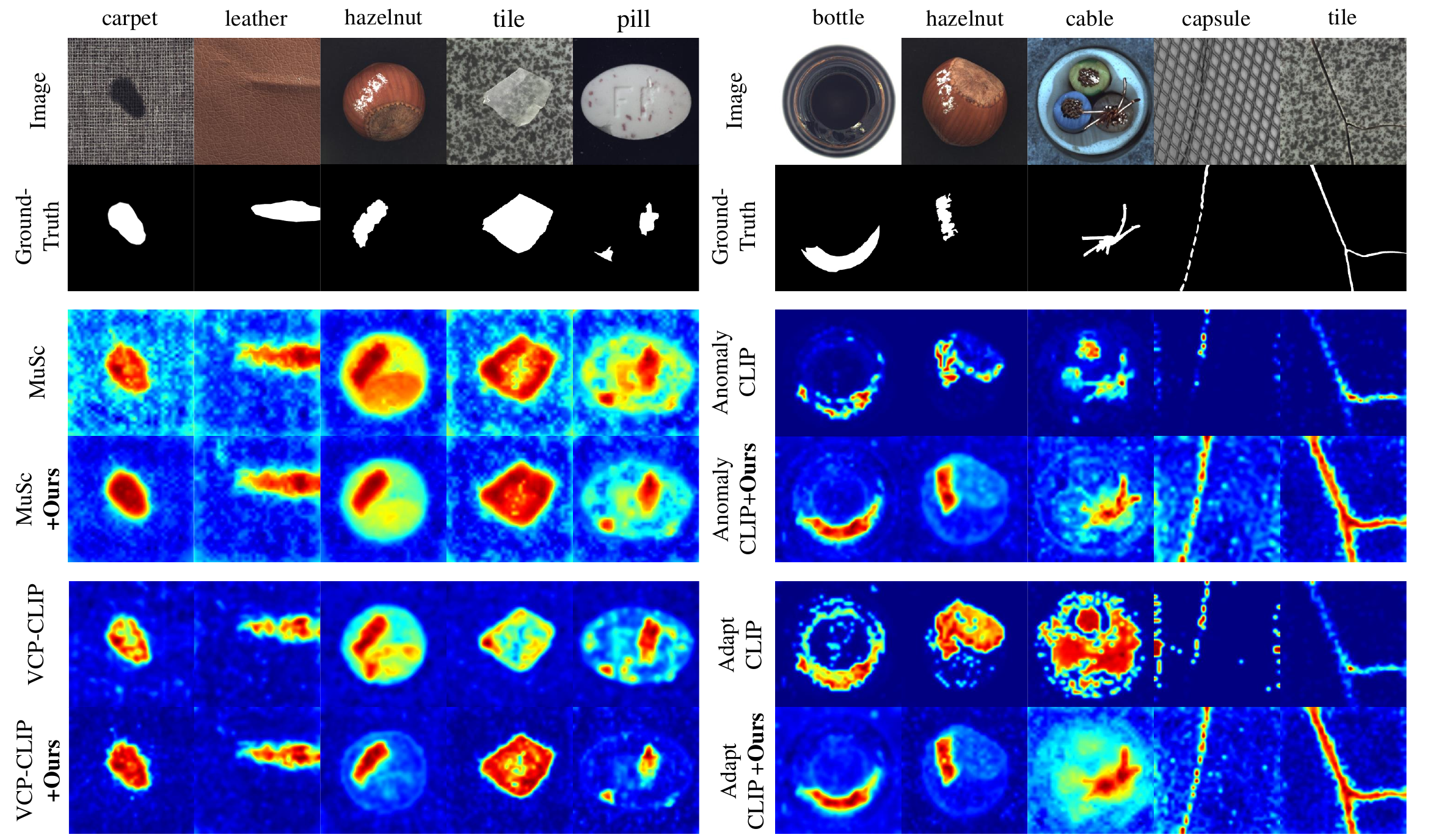}  
    \caption{Qualitative visualization of anomaly segmentation results on the MVTec AD benchmark. We compare the original anomaly maps of four state-of-the-art baselines (MuSc, VCP-CLIP, AnomalyCLIP, and AdaptCLIP) with their calibrated counterparts enhanced by AnoCalib.}
    \label{Figure4}
        \vspace{-0.1cm}
\end{figure*}

\tyma{In Table \ref{tab:results}, we compare our method with some state-of-the-art zero-shot methods on MVTec AD and VisA datasets.
In particular, various ZSAD baselines achieve consistent and significant performance improvements when integrated with AnoCalib. Furthermore, their resulting performance comprehensively surpasses that of current state-of-the-art ZSAD methods.

On MVTec AD, AnoCalib elevates AnomalyCLIP significantly in pixel-level detection: AUROC increases by \textbf{5.4\%}, F1-max by \textbf{22.9\%}, and AP by \textbf{30.0\%}. Image-level metrics also advance, with AUROC rising by \textbf{5.4\%}. When applying AnoCalib to MuSc, segmentation AUROC improves by \textbf{0.9\%} and F1-max by \textbf{5.9\%}.

On VisA, equipping AnomalyCLIP with AnoCalib pixel-level AUROC increases by \textbf{1.1\%}, F1-max by \textbf{13.7\%}, and AP by \textbf{13.8\%}. Image-level metrics also advance, with AUROC rising by \textbf{4.9\%}. When applying AnoCalib to MuSc, segmentation AUROC improves by \textbf{0.4\%} and F1-max by \textbf{2.3\%}.
These results confirm that our approach substantially strengthens both classification and segmentation capability. The marked gains in F1-max and AP reflect a better precision-recall balance and reduced false detections. More importantly, the pixel-level segmentation improvements highlight enhanced spatial accuracy in localizing anomalies, enabling more reliable distinction between true defects and texture variations. Integrated with our approach, various ZSAD methods consistently achieve performance improvements across evaluation metrics, demonstrating the strong robustness and competitive advance of AnoCalib.
\revision{We further applied AnoCalib to the DINOv2-based backbone used by these methods to examine whether our framework generalizes beyond CLIP ViT-L. The results show that AnoCalib improves most metrics on both MVTec AD and VisA, with particularly clear gains in pixel-level anomaly localization. For example, on MVTec AD, AnoCalib improves VisualAD from 91.3\% to 96.5\% in pixel-level AUROC and from 45.4\% to 63.8\% in pixel-level AP. On VisA, it improves AnomalyVFM from 94.6\% to 98.6\% in pixel-level AUROC and from 29.3\% to 47.5\% in pixel-level F1-max.
These results suggest that AnoCalib is not limited to CLIP ViT-L. It can also provide effective feature calibration for non-CLIP backbones such as DINOv2, especially for improving pixel-level anomaly segmentation. }

\subsection{Qualitative Results}
\revision{As shown in Fig. \ref{Figure4}, we compare the qualitative results of state-of-the-art ZSAD methods before and after integrating our approach.}
When integrated with our approach, AnomalyCLIP successfully segments the entire \revision{abnormal} regions for larger defects in categories such as bottle and hazelnut. For subtle defects in pill, it achieves finer detection with fewer false positives. Similarly, AnoCalib enhances AdaptCLIP and VCP-CLIP by significantly sharpening the boundaries of complex or thin anomalies, such as the defects in cable and tile, while effectively suppressing background interference. Furthermore, when applied to the discrepancy-based paradigm, our approach enables MuSc to substantially reduce background noise in texture-rich objects like carpet and leather. Meanwhile, for non-textured objects such as hazelnut and tile, it greatly minimizes both false positives and missed detections, demonstrating superior and robust segmentation performance across diverse defect types.}
\subsection{Ablation Study}
\tyma{
\noindent\textbf{The influence of optimization loss.}
In Table~\ref{tab:loss_ablation}, We conduct ablations on MVTec AD and VisA datasets to evaluate contributions of $\mathcal{{L}_{\text{align}}}$, $\mathcal{{L}_{\text{sep}}}$, and $\mathcal{{L}_{\text{hard}}}$. The results show that $\mathcal{{L}_{\text{align}}}$ binds normal and \revision{abnormal} regions with their corresponding text semantics, making the calibrated feature space more anomaly-aware, improving pixel-level AP by \textbf{3.5\%} on MVTec AD, and by \textbf{0.5\%} on VisA. For image-level tasks, they boost AP by \textbf{0.3\%} on MVTec AD, and by \textbf{1.7\%} on VisA. Additionally, $\mathcal{{L}_{\text{sep}}}$ optimizes anomaly feature distribution, further increasing pixel-level AP by \textbf{2.8\%} on MVTec AD, and by \textbf{1.3\%} on VisA, while image-level AP improves by \textbf{0.8\%} and \textbf{0.5\%} on MVTec AD and VisA. $\mathcal{{L}_{\text{Hard}}}$ further sharpens the boundary between difficult normal regions and subtle anomalies, explicitly enhancing the discriminability between confusing normal patterns and weak anomalies, further increasing pixel-level AP by \textbf{0.5\%} on MVTec AD, and by \textbf{0.9\%} on VisA, while image-level AP improves by \textbf{0.2\%} on MVTec AD, and by \textbf{0.3\%} on VisA.
}

\begin{table}[t]
\vspace{-0.1em}
\centering
\caption{Ablation study of Loss function in Pixel-F1, Pixel-AP, Image-F1 and Image-AP on MVTec AD and VisA.}
\resizebox{0.85\linewidth}{!}{
\begin{tabular}{@{}lccccccc@{}}
\toprule
\multirow{2}{*}{\textbf{Dataset}} & \multirow{2}{*}{\textbf{$\mathcal{{L}_{\text{align}}}$}} & \multirow{2}{*}{\textbf{$\mathcal{{L}_{\text{sep}}}$}} & \multirow{2}{*}{\textbf{$\mathcal{{L}_{\text{hard}}}$}} & \multicolumn{2}{c}{\textbf{Pixel-level (\%)}} & \multicolumn{2}{c}{\textbf{Image-level (\%)}} \\
\cmidrule(lr){5-6} \cmidrule(lr){7-8}
& & & & \textbf{F1} & \textbf{AP} & \textbf{F1} & \textbf{AP} \\
\midrule
\multirow{4}{*}{MVTec AD \cite{bergmann2019mvtec}} 
& $\times$ & $\times$ & $\times$ & 61.7 & 61.8 & 96.7 & 98.1 \\
& \checkmark & $\times$ & $\times$ & 63.9 & 65.3 & 97.0 & 98.4 \\
& \checkmark & \checkmark & $\times$ & 65.8 & 68.1 & 97.3 & 99.2 \\
& \checkmark & \checkmark & \checkmark & \textbf{66.2} & \textbf{68.6} & \textbf{97.5} & \textbf{99.4} \\
\midrule
\multirow{4}{*}{VisA \cite{zou2022spot}} 
& $\times$ & $\times$ & $\times$ & 48.5 & 44.8 & 86.8 & 90.6 \\
& \checkmark & $\times$ & $\times$ & 49.0 & 45.3 & 87.7 & 92.9 \\
& \checkmark & \checkmark & $\times$ & 51.0 & 46.6 & 88.5 & 93.4 \\
& \checkmark & \checkmark & \checkmark & \textbf{51.8} & \textbf{47.5} & \textbf{89.1} & \textbf{93.7} \\
\bottomrule
\end{tabular}}

\label{tab:loss_ablation}
\vspace{-0.4cm}
\end{table}

\tyma{
\noindent\textbf{The ablation of pseudo-normal image number \revision{$b^n$}.}
As shown in Table \ref{tab:ablation_h}, we conduct ablation studies on the MVTec AD and VisA datasets to evaluate the sensitivity of AnoCalib to the hyperparameter \revision{$b^n$} (number of pseudo-normal samples). Experimental results indicate that \revision{$b^n=5$} yields the optimal performance. When \revision{$b^n<5$}, the number of pseudo-abnormal samples decreases accordingly, and the insufficient dataset scale hinders generalization to unseen features. Conversely, excessively large \revision{$b^n$} values introduce \revision{abnormal} images into the pseudo-normal set, leading to erroneous feature learning and consequent performance degradation. Notably, the model demonstrates consistent performance with \revision{$b^n$} values around 5, confirming the robustness of our approach to this hyperparameter.}

\begin{table}[t]
\centering
\begin{minipage}{0.48\textwidth}
\caption{The ablation of pseudo-normal image number \revision{$b^n$} in Pixel-F1, Pixel-AP, Image-F1 and Image-AP on MVTec AD and VisA.}
\centering
\vspace{-0.5em}
\setlength{\tabcolsep}{2.5pt} 
\resizebox{\linewidth}{!}{
\begin{tabular}{@{}l@{\hspace{20pt}}c@{\hspace{20pt}}c@{\hspace{10pt}}c@{\hspace{10pt}}c@{\hspace{10pt}}c@{}}
\toprule
\multirow{2}{*}{\textbf{Dataset}} & \multirow{2}{*}{\textbf{\revision{$b^n$}}} & \multicolumn{2}{c}{\textbf{Pixel-level (\%)}} & \multicolumn{2}{c}{\textbf{Image-level (\%)}} \\
\cmidrule(lr){3-4} \cmidrule(lr){5-6}
& & \textbf{F1} & \textbf{AP} & \textbf{F1} & \textbf{AP} \\
\midrule
\multirow{5}{*}{MVTec AD} 
& 1 & 64.3 & 66.2 & 96.7 & 98.6 \\
& 3 & 65.2 & 67.6 & 97.1 & 99.2 \\
& 5 & \textbf{66.2} & \textbf{68.6} & \textbf{97.5} & \textbf{99.4} \\
& 7 & 64.9 & 67.2 & 96.8 & 99.0 \\
& 9 & 64.7 & 66.8 & 96.8 & 98.9 \\
\midrule
\multirow{5}{*}{VisA} 
& 1 & 48.9 & 45.2 & 88.5 & 92.9 \\
& 3 & 50.5 & 46.6 & 89.2 & 93.7 \\
& 5 & \textbf{51.2} & \textbf{47.3} & \textbf{89.6} & \textbf{94.0} \\
& 7 & 50.2 & 46.0 & 89.0 & 93.6 \\
& 9 & 49.3 & 44.8 & 88.8 & 93.3 \\
\bottomrule
\end{tabular}}

\label{tab:ablation_h}
\vspace{-0.5em}
\end{minipage}
\hfill
\begin{minipage}{0.48\textwidth}
\centering
\caption{Ablation study of \revision{$b^a$} in pseudo-anomaly synthesis in Pixel-F1, Pixel-AP, Image-F1 and Image-AP on MVTec AD and VisA.}
\vspace{-0.5em}
\setlength{\tabcolsep}{2.5pt} 
\resizebox{\linewidth}{!}{
\begin{tabular}{@{}l@{\hspace{20pt}}c@{\hspace{20pt}}c@{\hspace{10pt}}c@{\hspace{10pt}}c@{\hspace{10pt}}c@{}}
\toprule
\multirow{2}{*}{\textbf{Dataset}} & \multirow{2}{*}{\textbf{\revision{$b^a$}}} & \multicolumn{2}{c}{\textbf{Pixel-level (\%)}} & \multicolumn{2}{c}{\textbf{Image-level (\%)}} \\
\cmidrule(lr){3-4} \cmidrule(lr){5-6}
& & \textbf{F1} & \textbf{AP} & \textbf{F1} & \textbf{AP} \\
\midrule
\multirow{5}{*}{MVTec AD} 
& 1 & 64.8 & 66.9 & 96.8 & 98.3 \\
& 3 & 66.0 & 67.8 & 97.1 & 99.0 \\
& 5 & \textbf{66.2} & \textbf{68.6} & \textbf{97.5} & \textbf{99.4} \\
& 7 & 65.6 & 67.5 & 97.0 & 98.9 \\
& 9 & 64.8 & 67.1 & 96.9 & 98.8 \\
\midrule
\multirow{5}{*}{VisA} 
& 1 & 49.1 & 45.1 & 87.9 & 92.8 \\
& 3 & 50.1 & 45.9 & 88.2 & 93.6 \\
& 5 & \textbf{51.2} & \textbf{47.3} & \textbf{89.6} & \textbf{94.0} \\
& 7 & 50.8 & 46.2 & 89.1 & 93.5 \\
& 9 & 49.6 & 45.9 & 88.2 & 93.2 \\
\bottomrule
\end{tabular}}

\label{tab:ablation_v}
\vspace{-0.5em}
\end{minipage}
\end{table}

\tyma{
\noindent\textbf{The ablation of \revision{$b^a$} in pseudo-anomaly synthesis.}
In Table \ref{tab:ablation_v}, we conduct ablation studies on the MVTec AD and VisA datasets to evaluate the sensitivity of AnoCalib to the hyperparameter \revision{$b^a$} . Experimental results indicate that \revision{$b^a=5$} yields the optimal performance. When \revision{$b^a<5$}, the insufficient number of pseudo-abnormal samples results in underrepresented \revision{abnormal} features, thereby hindering their effective optimization. When \revision{$b^a>5$}, an imbalanced distribution where normal features are significantly outnumbered by pseudo-abnormal ones is likewise detrimental to the optimization of our unified feature space. Therefore, \revision{$b^a=5$} represents the most balanced configuration, effectively optimizing the feature space for peak performance. While a significant increase in \revision{$b^a$} notably impacts our method, the performance remains robust within a certain range of \revision{$b^a$}.
}

\begin{table}[t]
\centering
\begin{minipage}{0.48\textwidth}
\caption{Ablation study of Pseudo-Anomaly Synthesis strategy in Pixel-F1, Pixel-AP, Image-F1 and Image-AP on MVTec AD and VisA.}
\renewcommand{\arraystretch}{1.4} 
\vspace{0pt}
\centering
\vspace{-0.5em}
\setlength{\tabcolsep}{2.5pt} 
\resizebox{\linewidth}{!}{
\begin{tabular}{@{}l@{\hspace{10pt}}c@{\hspace{10pt}}c@{\hspace{5pt}}c@{\hspace{5pt}}c@{\hspace{5pt}}c@{}}
\toprule
\multirow{2}{*}{\textbf{Dataset}} & \multirow{2}{*}{\makebox[2.2cm][c]{\textbf{Strategy}}} & \multicolumn{2}{c}{\textbf{Pixel-level (\%)}} & \multicolumn{2}{c}{\textbf{Image-level (\%)}} \\
\cmidrule(lr){3-4} \cmidrule(lr){5-6}
& & \textbf{F1} & \textbf{AP} & \textbf{F1} & \textbf{AP} \\
\midrule
\multirow{3}{*}{MVTec AD} 
& DRAEM \cite{zavrtanik2021draem} & \textbf{66.2} & \textbf{68.6} & 97.5 & \textbf{99.4} \\
& CutPaste \cite{li2021cutpaste} & 65.8 & 68.1 & 97.2 & 99.0 \\
& SeaS \cite{dai2025seas} & 66.0 & 68.5 & \textbf{97.6} & \textbf{99.4} \\
\midrule
\multirow{3}{*}{VisA} 
& DRAEM \cite{zavrtanik2021draem} & 51.2 & 47.3 & 89.6 & 94.0 \\
& CutPaste \cite{li2021cutpaste} & 50.8 & 47.1 & 89.4 & 93.7 \\
& SeaS \cite{dai2025seas} & \textbf{51.4} & \textbf{47.6} & \textbf{90.0} & \textbf{94.4} \\
\bottomrule
\end{tabular}}

\label{tab:Pseudo-Anomaly Synthesis strategy}
\vspace{-0.5em}
\end{minipage}
\hfill
\begin{minipage}{0.48\textwidth}
\caption{Ablation study of hyperparameter $\tau$ in hard regions aggregation in Pixel-F1, Pixel-AP, Image-F1 and Image-AP on MVTec AD and VisA.}
\renewcommand{\arraystretch}{1.15} 
\vspace{15pt}
\centering
\vspace{-0.5em}
\setlength{\tabcolsep}{2.5pt} 
\resizebox{\linewidth}{!}{
\begin{tabular}{@{}lccccc@{}}
\toprule
\multirow{2}{*}{\textbf{Dataset}} & \multirow{2}{*}{\makebox[2.2cm][c]{\textbf{$\tau$}}} & \multicolumn{2}{c}{\textbf{Pixel-level (\%)}} & \multicolumn{2}{c}{\textbf{Image-level (\%)}} \\
\cmidrule(lr){3-4} \cmidrule(lr){5-6}
& & \textbf{F1} & \textbf{AP} & \textbf{F1} & \textbf{AP} \\
\midrule
\multirow{3}{*}{MVTec AD} 
& 0.1 & \textbf{66.2} & \textbf{68.6} & \textbf{97.5} & \textbf{99.4} \\
& 0.3 & 66.0 & 68.2 & 97.4 & 99.3 \\
& 0.5 & 66.0 & 68.4 & 97.4 & 99.4 \\
\midrule
\multirow{3}{*}{VisA} 
& 0.1 & \textbf{51.2} & \textbf{47.3} & \textbf{89.6} & \textbf{94.0} \\
& 0.3 & 50.9 & 46.8 & 89.5 & 93.8 \\
& 0.5 & 51.0 & 47.2 & 89.6 & 93.9 \\
\bottomrule
\end{tabular}}

\label{tab:tau_in_hard_regions_aggregation}
\vspace{-0.5em}
\end{minipage}
\end{table}

\tyma{
\noindent\textbf{The ablation of pseudo-anomaly synthesis strategy.} By default, our approach relies on the DRAEM texture dataset to synthesize \revision{abnormal} samples. To investigate the impact of different synthesis strategies, Table \ref{tab:Pseudo-Anomaly Synthesis strategy} additionally evaluates two alternative methods: CutPaste, which extracts textures from other pseudo-normal images, and SeaS, which learns synthesis patterns directly from authentic anomaly images. As expected, SeaS attains the highest performance by leveraging real \revision{abnormal} cues. Meanwhile, the unsupervised texture-based approaches, DRAEM and CutPaste, yield highly consistent results, exhibiting a marginal performance, which indicates strong robustness to Pseudo-Anomaly Synthesis strategy.

\noindent\textbf{The ablation of hyperparameter \revision{$\tau_{agg}$} in hard regions aggregation.} In Table \ref{tab:tau_in_hard_regions_aggregation}, we conduct ablation studies on the MVTec AD and VisA datasets to evaluate the sensitivity of our method to the hyperparameter \revision{$\tau_{agg}$}. Experimental results demonstrate that \revision{$\tau_{agg}=0.1$} yields the optimal performance. This suggests that focusing more heavily on the most ambiguous representations among the hard examples facilitates the model in learning the boundary between hard normal regions and subtle anomalies. \revision{Meanwhile, the performance variation across different \revision{$\tau_{agg}$} values remains below 0.5\%, which indicates strong robustness to \revision{$\tau_{agg}$} in hard-sample aggregation.}
}

\begin{table*}[t]
  \centering
  \caption{Comparison with Different Baselines on MVTec AD and VisA Datasets with Different Selected Number \revision{$s_{warm}$}.}
  \resizebox{0.9\linewidth}{!}{
  \begin{tabular}{lc cccc cccc}
    \toprule
    \multirow{3}{*}{\textbf{Baselines}} & \multirow{3}{*}{\revision{$s_{warm}$}} & \multicolumn{4}{c}{\textbf{MVTec AD}} & \multicolumn{4}{c}{\textbf{VisA}} \\
    \cmidrule(lr){3-6} \cmidrule(lr){7-10}
    & & \multicolumn{2}{c}{\textbf{Pixel-level(\%)}} & \multicolumn{2}{c}{\textbf{Image-level(\%)}} & \multicolumn{2}{c}{\textbf{Pixel-level(\%)}} & \multicolumn{2}{c}{\textbf{Image-level(\%)}} \\
    \cmidrule(lr){3-4} \cmidrule(lr){5-6} \cmidrule(lr){7-8} \cmidrule(lr){9-10}
    & & \textbf{F1} & \textbf{AP} & \textbf{F1} & \textbf{AP} & \textbf{F1} & \textbf{AP} & \textbf{F1} & \textbf{AP} \\
    \midrule
    \multirow{3}{*}{AnomalyCLIP}
    & 2 & 61.7 & 64.0 & 93.1 & 98.3 & 41.8 & 34.7& 84.3 & \textbf{88.2} \\
    & 3 & \textbf{62.0} & \textbf{64.5} & \textbf{96.0} & \textbf{98.5} & \textbf{42.0} & \textbf{35.1} & \textbf{84.4} & \textbf{88.2} \\
    & 4 & 59.4 & 61.0 & 95.7 & 98.2 & 40.4 & 33.6 & 83.9 & 88.0 \\
    \midrule
    \multirow{3}{*}{MuSc$^\ast$}
    & 2 & \textbf{66.8} & 68.1 & 97.4 & 99.1 & 51.3 & 47.2 & 88.9 & 93.5 \\
    & 3 & 66.2 & \textbf{68.6} & \textbf{97.6} & \textbf{99.4} & \textbf{51.7} & \textbf{47.4} & \textbf{89.1} & \textbf{93.7} \\
    & 4 & 65.0 & 66.6 & 95.4 & 98.4 & 50.5 & 46.5 & 88.4 & 92.8 \\
    \bottomrule
  \end{tabular}}

  \label{tab:comparison_s}
\end{table*}

\tyma{

\noindent\textbf{The ablation of selected number \revision{$s_{warm}$} in cold-start self-bootstrapping.} In Table \ref{tab:comparison_s}, we conduct ablations on the MVTec AD and VisA datasets to evaluate the impact of the selected number \revision{$s_{warm}$}, which controls the proportion \revision{$1/s_{warm}$} of the warm-up subset. Experimental results indicate that \revision{$s_{warm}=3$} yields the optimal performance across different baselines. When \revision{$s_{warm}>3$}, the size of the warm-up subset is significantly reduced. Consequently, when selecting $b^n$ pseudo-normal images from this restricted candidate pool, actual \revision{abnormal} samples are inevitably mixed into the pseudo-normal set. This contamination severely misguides the anomaly-aware representation learning process, leading to a noticeable performance degradation. Conversely, when \revision{$s_{warm}<3$}, the enlarged warm-up subset has almost no impact on performance, as the calibration process does not gain further discriminative information from the redundant samples, while it unnecessarily increases the computational overhead during the cold-start phase. Therefore, \revision{$s_{warm}=3$} is empirically adopted as a well-balanced choice, ensuring a sufficiently pure pseudo-normal candidate pool for robust self-bootstrapping without sacrificing test-time efficiency.}

\begin{table*}[t]
  \centering

  \caption{Ablation study on the number of real \revision{abnormal} images incorporated into \revision{$b^n$} in terms of Pixel-F1, Pixel-AP, Image-F1, and Image-AP on MVTec AD and VisA.}

  \resizebox{0.9\linewidth}{!}{
  \begin{tabular}{lc cccc cccc}
    \toprule
    \multirow{3}{*}{\textbf{Baselines}} & \multirow{3}{*}{\textbf{number}} & \multicolumn{4}{c}{\textbf{MVTec AD}} & \multicolumn{4}{c}{\textbf{VisA}} \\
    \cmidrule(lr){3-6} \cmidrule(lr){7-10}
    & & \multicolumn{2}{c}{\textbf{Pixel-level(\%)}} & \multicolumn{2}{c}{\textbf{Image-level(\%)}} & \multicolumn{2}{c}{\textbf{Pixel-level(\%)}} & \multicolumn{2}{c}{\textbf{Image-level(\%)}} \\
    \cmidrule(lr){3-4} \cmidrule(lr){5-6} \cmidrule(lr){7-8} \cmidrule(lr){9-10}
    & & \textbf{F1} & \textbf{AP} & \textbf{F1} & \textbf{AP} & \textbf{F1} & \textbf{AP} & \textbf{F1} & \textbf{AP} \\
    \midrule
    \multirow{3}{*}{AnomalyCLIP}
    & 0 & \textbf{62.0} & \textbf{64.5} & \textbf{96.0} & \textbf{98.5} & \textbf{42.0} & \textbf{35.1} & \textbf{84.4} & \textbf{88.2} \\
    & 1 & 61.7 & 64.1 & 95.5 & 98.2 & 41.4 & 34.2& 83.8 & 88.0 \\
    & 2 & 61.0 & 63.6 & 95.1 & 97.6 & 40.6 & 33.6& 83.0 & 87.0 \\
    & 3 & 59.3 & 62.7 & 94.7 & 97.1 & 39.7 & 32.5& 82.3 & 86.5 \\
    & 4 & 57.1 & 61.3 & 93.2 & 96.7 & 39.5 & 32.0& 81.9 & 86.2 \\
    & 5 & 55.2 & 59.5 & 92.7 & 96.1 & 38.6 & 30.7& 81.1 & 85.6 \\
    \midrule
    \multirow{3}{*}{MuSc$^\ast$}
    & 0 & \textbf{66.2} & \textbf{68.6} & \textbf{97.6} & \textbf{99.4} & \textbf{51.7} & \textbf{47.4} & \textbf{89.1} & \textbf{93.7} \\
    & 1 & 66.1 & 68.3 & 97.4 & 99.1 & 51.5 & 47.3& 89.0 & 93.5 \\
    & 2 & 65.7 & 67.9 & 97.3 & 98.9 & 51.2 & 47.1& 88.8& 93.0 \\
    & 3 & 65.1 & 66.9 & 97.2 & 98.9 & 51.0 & 47.0& 88.7 & 92.8 \\
    & 4 & 64.2 & 65.5 & 97.2 & 98.8 & 49.8 & 46.8& 88.7 & 92.7 \\
    & 5 & 63.1 & 63.7 & 97.1 & 98.7 & 49.5 & 46.6& 88.5 & 92.4 \\
    \bottomrule
\vspace{-0.4cm}
  \end{tabular}}

  \label{ablation_abnormal_in_V}
        \vspace{-0.2cm}
\end{table*}

\noindent\textbf{Effect of anomaly contamination in pseudo-normal samples}. By default, our approach relies on a pseudo-normal cold-start image set \revision{$b^a$} to synthesize pseudo-anomalies. To investigate the impact of anomaly contamination in practical scenarios, Table \ref{ablation_abnormal_in_V} additionally evaluates the settings where we manually inject a varying number of real \revision{abnormal} images into \revision{$b^a$}. As expected, incorporating real anomalies leads to a slight performance degradation, and the metrics decrease slightly more as the number of mixed \revision{abnormal} images increases. \revision{When the subset consists entirely of abnormal images, as expected, compared to a subset with only a few mixed-in anomalies, the downstream performance does experience a decline due to severe anomaly contamination. However, remarkably, AnoCalib still manages to improve upon the original backbone's performance to a certain extent. This demonstrates that our method maintains a strong degree of robustness even under extreme and highly adversarial sampling conditions}, since the synthesized anomaly patches are relatively large in scale, which possess a high probability of covering and masking the inherent defective regions within those mistakenly included \revision{abnormal} images. Meanwhile, the models under different number of real \revision{abnormal} images settings yield highly consistent results, exhibiting a marginal performance drop, which indicates strong robustness to impure cold-start data.

\begin{figure*}[!t]
    \centering
    \includegraphics[width=0.95\textwidth]{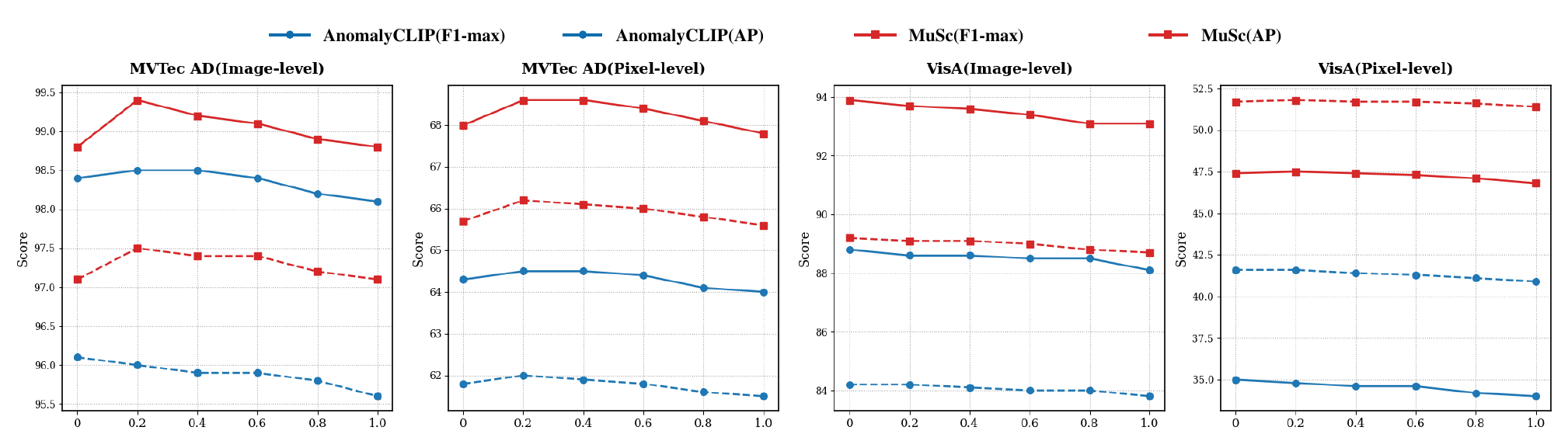}  
    \vspace{-0.4cm}
    \caption{The ablation of hyperparameter $\beta$ in anomaly separation loss.}
    \vspace{-0.6cm}
    \label{ablation of hyperparameter beta}
\end{figure*}

\noindent\tyma{\textbf{The ablation of hyperparameter $\beta$ in anomaly separation loss.} In Fig. \ref{ablation of hyperparameter beta}, we conduct ablations to evaluate the sensitivity of the loss weight $\beta$. Notably, we observe a certain degree of performance degradation when $\beta$ is set excessively large. This decline occurs because an overly large $\beta$ pushes the \revision{abnormal} features too aggressively, causing the distribution of \revision{abnormal} visual representations to become overly dispersed in the latent space. Such a scattered feature distribution is highly detrimental to the effective cross-modal alignment between the \revision{abnormal} visual features and the corresponding \revision{abnormal} textual prompts. Therefore, an appropriate $\beta$ is essential to separate anomalies while maintaining a compact \revision{abnormal} feature space.}

\begin{figure*}[!t]
    \centering
    \includegraphics[width=0.95\textwidth]{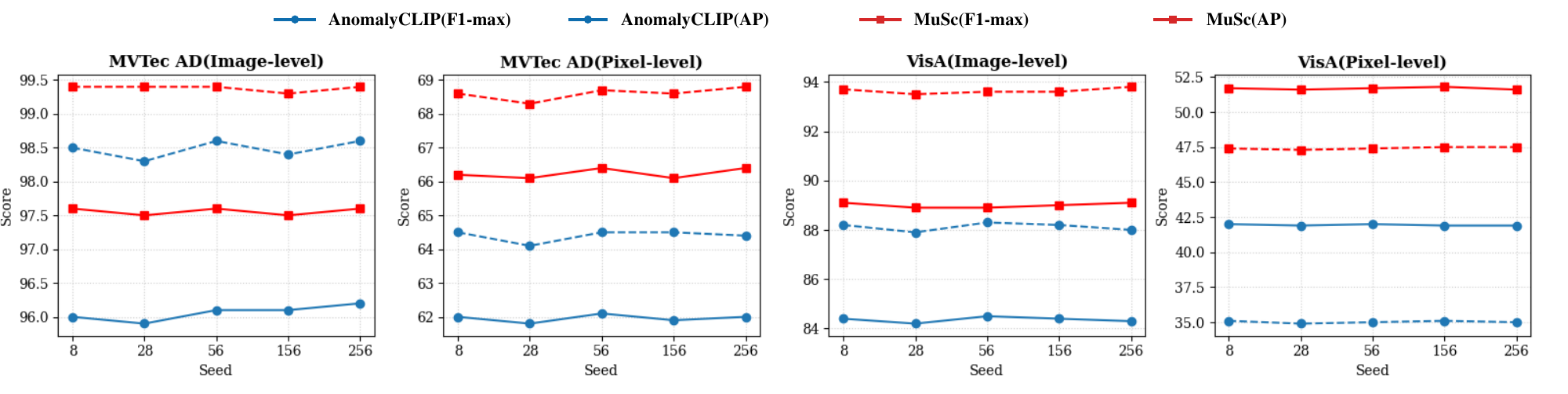}  
    \vspace{-0.4cm}
    \caption{The effect of sampling in Label-Free Cold-Start Self-Bootstrapping.}
    \vspace{-0.2cm}
    \label{figure6}
\end{figure*}

\noindent\revision{\textbf{Effect of sampling in Label-Free Cold-Start Self-Bootstrapping.}
To evaluate the effect of sampling variance, we conducted repeated experiments using different random seeds to sample the small warm-up subset from the test set. The experimental results in Fig. \ref{figure6} demonstrate that the variance across different sampled subsets has almost no impact on the final downstream performance. This minimal variance confirms that our self-bootstrapping strategy is highly stable and inherently robust to the randomness of test set sampling.
}

\revision{\noindent \textbf{Comparison with different test-time training methods.}
To evaluate the effectiveness of our test-time adaptation mechanism, we compare AnoCalib with several established Test-Time Training (TTA) methods, including TIPI\cite{nguyen2023tipi}, SAR\cite{niutowards}, DeYO\cite{leeentropy}, and TTT4AS\cite{costanzino2024test}, as detailed in Table \ref{tab:comparison_TTA}. As shown in the results, general TTA methods bring only marginal and sometimes unstable improvements when directly applied to ZSAD baselines. For VCP-CLIP on MVTec AD, the best general TTA method improves pixel-level F1-max/AP by only 0.7/0.6\%, while AnoCalib improves them by 12.7/15.4\%. TTT4AS performs better than the general TTA methods on several pixel-level metrics, which is expected since it is designed for anomaly segmentation. However, its gains are still limited under the zero-shot adaptation setting. For example, on MuSc* with MVTec AD, TTT4AS improves pixel-level F1-max/AP by 1.1/1.6\%, whereas AnoCalib improves them by 4.4/6.6\%.
These results suggest that the main advantage of AnoCalib lies in pixel-level anomaly localization. General TTA methods mainly optimize task-agnostic objectives, such as entropy minimization, prediction consistency, or self-generated pseudo-labels. These objectives can slightly adjust the model predictions, but they do not explicitly improve the separation between normal and abnormal features. TTT4AS is more related to anomaly segmentation, so it performs better than general TTA methods on some pixel-level metrics. However, it is not specifically designed for zero-shot feature calibration across different ZSAD paradigms. In contrast, AnoCalib uses label-free pseudo-anomaly generation to provide a direct anomaly-aware supervision signal, which better calibrates the normal-abnormal feature boundary and leads to larger localization gains.}

\begin{table*}[t]
    \centering
    
    \caption{Comparison with different test-time training methods on MVTec AD and VisA.}
    \resizebox{\linewidth}{!}{
    
    \begin{tabular}{llccccccc}
        \toprule
        \multirow{2}{*}{\textbf{Datasets}} & \multirow{2}{*}{\textbf{Methods}} & \multicolumn{4}{c}{\textbf{Pixel-level}} & \multicolumn{3}{c}{\textbf{Image-level}} \\
        \cmidrule(lr){3-6} \cmidrule(lr){7-9}
        & & AUROC & AUPRO & F1-max & AP & AUROC & F1-max & AP \\
        \midrule
        \midrule
        
        \multirow{14}{*}{\textbf{MVTec AD}} 
        & VCP-CLIP & 92.0 & 87.3 & 49.4 & 49.1 & 92.1 & 91.7 & 95.5 \\
        & ~ + TIPI & 92.1 & 87.2 & 49.3 & 49.1 & 90.0 & 91.8 & 95.6 \\
        & ~ + SAR & 92.1 & 87.3 & 49.3 & 49.1 & 89.7 & 91.9 & 95.5 \\
        & ~ + DeYO & 91.9 & 87.0 & 49.1 & 48.7 & 90.6 & 92.1 & 95.6 \\
        & ~ + TTT4AS & 92.2 & 87.5 & 50.1 & 49.7 & 89.9 & 91.8 & 95.7 \\
        & ~ + \textbf{Ours} & \textbf{96.7} & \textbf{92.9} & \textbf{62.1} & \textbf{64.5} & \textbf{97.0} & \textbf{96.1} & \textbf{98.6} \\
        \cmidrule{2-9}
        & MuSc & 97.3 & 93.8 & 62.6 & 62.7 & 97.8 & 97.5 & 99.1 \\
        & MuSc* & 97.1 & 93.3 & 61.8 & 62.0 & 97.4 & 97.1 & 98.9 \\
        & ~ + TIPI & 97.1 & 93.5 & 62.2 & 62.4 & 97.6 & 97.2 & 99.0 \\
        & ~ + SAR & 97.1 & 93.5 & 62.2 & 62.3 & 97.5 & 97.0 & 98.9 \\
        & ~ + DeYO & 97.2 & 93.7 & 62.5 & 62.7 & 97.7 & 97.1 & 98.9 \\
        & ~ + TTT4AS & 97.2 & 93.9 & 62.9 & 63.6 & 97.0 & 97.3 & 98.3 \\
        & ~ + \textbf{Ours} & \textbf{98.1} & \textbf{94.7} & \textbf{66.2} & \textbf{68.6} & \textbf{98.4} & \textbf{97.6} & \textbf{99.4} \\
        \midrule
        
        \multirow{14}{*}{\textbf{VisA}} 
        & VCP-CLIP & 95.7 & 90.7 & 34.7 & 31.0 & 83.8 & 81.5 & 87.3 \\
        & ~ + TIPI & 95.8 & 90.5 & 35.2 & 29.7 & 83.6 & 81.5 & 87.4 \\
        & ~ + SAR & 95.8 & 90.4 & 35.0 & 29.6 & 83.3 & 81.4 & 86.9 \\
        & ~ + DeYO & 95.8 & 90.1 & 34.6 & 29.1 & 83.3 & 81.5 & 86.7 \\
        & ~ + TTT4AS & 95.8 & 90.9 & 36.0 & 31.5 & 83.7 & 81.5 & 87.1 \\
        & ~ + \textbf{Ours} & \textbf{97.0} & \textbf{91.3} & \textbf{43.2} & \textbf{36.2} & \textbf{87.9} & \textbf{84.4} & \textbf{89.3} \\
        \cmidrule{2-9}
        & MuSc & 98.8 & 92.7 & 48.8 & 45.1 & 92.8 & 89.5 & 93.5 \\
        & MuSc* & 98.7 & 92.2 & 48.8 & 45.0 & 92.5 & 88.8 & 93.4 \\
        & ~ + TIPI & 98.7 & 92.6 & 48.9 & 45.4 & 92.6 & 89.0 & 93.3 \\
        & ~ + SAR & 98.7 & 92.5 & 49.0 & 45.4 & 93.0 & 89.1 & 93.8 \\
        & ~ + DeYO & 98.6 & 92.5 & 48.4 & 44.6 & 92.8 & 89.8 & 93.5 \\
        & ~ + TTT4AS & 98.8 & 92.8 & 49.4 & 46.1 & 91.4 & \textbf{90.0} & 92.7 \\
        & ~ + \textbf{Ours} & \textbf{98.8} & \textbf{93.1} & \textbf{51.7} & \textbf{47.4} & \textbf{93.1} & 89.1 & \textbf{93.7} \\
        \bottomrule
    \end{tabular}
    }
      \label{tab:comparison_TTA}
\end{table*}

\begin{table*}[t]
\centering
\caption{\revision{Ablation study on the selection of ViT layers for inserting lightweight adapters on the MVTec AD dataset. The original default configuration is highlighted in bold.}}
\label{tab:layer_ablation}
\resizebox{\textwidth}{!}{%

\begin{tabular}{l l cccc ccc}
\toprule
\multirow{2}{*}{\textbf{Dataset}} & \multirow{2}{*}{\textbf{Selected Layers}} & \multicolumn{4}{c}{\textbf{Pixel-level (\%)}} & \multicolumn{3}{c}{\textbf{Image-level (\%)}} \\
\cmidrule(r){3-6} \cmidrule(l){7-9}
& & \textbf{AUROC} & \textbf{AUPRO} & \textbf{F1-max} & \textbf{AP} & \textbf{AUROC} & \textbf{F1-max} & \textbf{AP} \\
\midrule
\multirow{9}{*}{\textbf{MVTec AD}} 
& (1, 7, 13, 19)    & 97.9 & 94.4 & 65.6 & 67.9 &97.9 & 97.4& 99.2 \\
& (2, 8, 14, 20)    & 98.0 & 94.5 & 65.6 & 68.0 & 98.0 & 97.4 & 99.2 \\
& (3, 9, 15, 21)    & 97.9 & 94.6 & 65.7 & 68.2 & 98.1 & 97.4 & 99.3 \\
& (4, 10, 16, 22)   & 98.0 & 94.6 & 65.9 & 68.6 & 98.2 & 97.4 & 99.3 \\
& (5, 11, 17, 23)   & 98.0 & 94.5 & 65.8& 68.2 &98.3 & 97.5 & 99.4\\
& \textbf{(6, 12, 18, 24)} & \textbf{98.1} & \textbf{94.7} & \textbf{66.2} & \textbf{68.6} & \textbf{98.4} & \textbf{97.6} & \textbf{99.4} \\
\cmidrule{2-9}
& (6, 12, 18)       & 97.8 & 94.5 & 65.6 & 67.8 & 98.0 & 97.4 & 99.2 \\
& (6, 12)           & 97.5 & 94.2& 64.5 & 65.8 & 97.9 & 97.3 & 99.1 \\
& (6)              & 97.3 & 93.9 & 63.1 & 63.6 & 97.7 & 97.1 & 99.0 \\
& (null)            & 97.1 & 93.3 & 61.8 & 62.0 & 97.4 & 97.1 & 98.9 \\
\bottomrule
\end{tabular}%
} 
      \label{tab:comparison_layer}
\end{table*}

\revision{\noindent \textbf{Ablation study on the selection of ViT layers for inserting lightweight adapters.} In Table \ref{tab:comparison_layer}, we conduct a comprehensive ablation study on the MVTec AD dataset to evaluate the impact of inserting lightweight adapters across different ViT layers. The experimental results reveal two key findings regarding feature granularity. First, the results show that the performance is relatively stable across different layer choices, indicating that AnoCalib is not overly sensitive to the exact insertion position. Nevertheless, inserting adapters at the last block of each feature group, i.e., layers (6, 12, 18, 24), consistently gives the best overall results. This suggests that the last block of each group provides a more consolidated representation at the corresponding feature granularity, making it a suitable position for lightweight calibration. Second, we observe that calibrating all four feature levels performs better than using fewer levels. When the number of calibrated levels is reduced from (6, 12, 18, 24) to (6, 12, 18), (6, 12), and (6), the performance gradually decreases, especially for pixel-level metrics such as F1-max and AP. This supports our design choice of multi-level calibration, as anomaly localization benefits from features at multiple granularities.}

\revision{\noindent \textbf{Generalization to Diverse Baselines.}
To evaluate the plug-and-play capability and universality of the proposed feature calibration pipeline, we integrate it with other standard anomaly detection frameworks, specifically PatchCore and Dinomaly. As shown in Table \ref{tabunsupervised}, our method yields consistent performance improvements across both feature-matching and VFM-based paradigms on the target benchmarks. This confirms that the proposed optimization strategy is not limited to the default backend but exhibits strong robustness for generalized backbone calibration.}
\begin{table*}[htbp]
  \centering
  \caption{Study of Generalization to Diverse Baselines.}
  \label{tab:generalization_baselines}
  \resizebox{\linewidth}{!}{
  
    \begin{tabular}{l l c c c c c c c c}
    \toprule
    \multirow{2}{*}{Datasets} & \multirow{2}{*}{Methods} & \multirow{2}{*}{Backbone} & \multicolumn{4}{c}{Pixel-level} & \multicolumn{3}{c}{Image-level} \\
    \cmidrule(lr){4-7} \cmidrule(lr){8-10}
    & & & AUROC & F1-max & AP & AUPRO & AUROC & F1-max & AP \\
    \midrule
    \multirow{4}{*}{MVTec AD} 
    & PatchCore\cite{roth2022towards} & \multirow{4}{*}{CLIP-Large} & 97.9 & 62.3 & 62.3 & 93.9 & 98.2 & 97.3 & 98.9 \\
    & PatchCore+Ours & & 98.0 & 64.5 & 65.1 & 94.2 & 98.3 & 97.6 & 99.3 \\
    & Dinomaly\cite{guo2025dinomaly} & & 98.5 & 70.5 & 70.0 & 95.1 & 99.8 & 99.9 & 99.5 \\
    & Dinomaly+Ours & & 98.6 & 71.2 & 71.0 & 95.3 & 99.8 & 99.9 & 99.6 \\
    \midrule
    \multirow{4}{*}{VisA} 
    & PatchCore\cite{roth2022towards} & \multirow{4}{*}{CLIP-Large} & 98.5 & 49.0 & 43.6 & 91.3 & 94.0 & 90.1 & 95.0 \\
    & PatchCore+Ours & & 98.7 & 51.2 & 47.0 & 92.6 & 93.9 & 90.2 & 95.2 \\
    & Dinomaly\cite{guo2025dinomaly} & & 99.1 & 55.7 & 57.3 & 94.8 & 98.9 & 99.1 & 96.1 \\
    & Dinomaly+Ours & & 99.1 & 56.2 & 58.0 & 95.0 & 99.0 & 99.2 & 96.3 \\
    \bottomrule
    \end{tabular}
  }\label{tabunsupervised}
\end{table*}
\begin{table*}[htbp]
  \centering
  \caption{Comparison of different Fine-Tuning Strategies.}
  \label{tab:finetuning_strategies}
  \resizebox{\linewidth}{!}{
  
    \begin{tabular}{l l c c c c c c c}
    \toprule
    \multirow{2}{*}{Datasets} & \multirow{2}{*}{Methods} & \multicolumn{4}{c}{Pixel-level} & \multicolumn{3}{c}{Image-level} \\
    \cmidrule(lr){3-6} \cmidrule(lr){7-9}
    & & AUROC  & F1-max & AP& AUPRO & AUROC & F1-max & AP \\
    \midrule
    \multirow{5}{*}{MVTec AD} 
    & MuSc & 97.3 & 62.6 & 62.7 & 93.8 & 97.8 & 97.5 & 99.1 \\
    & MuSc* & 97.1 & 61.8 & 62.0 & 93.3 & 97.4 & 97.1 & 98.9 \\
    & MuSc*+Ours & 98.1 & 66.2 & 68.6 & 94.7 & 98.4 & 97.6 & 99.4 \\
    & MuSc*+LoRA\cite{hu2022lora} ($r=16, \alpha=16$) & 97.2 & 63.0 & 63.9 & 93.7 & 97.9 & 97.4 & 99.1 \\
    & MuSc*+LoRA\cite{hu2022lora} ($r=16, \alpha=4$) & 98.5 & 65.9 & 67.8 & 94.3 & 98.0 & 97.8 & 99.2 \\
    \midrule
    \multirow{5}{*}{VisA} 
    & MuSc & 98.8 & 48.8 & 45.1 & 92.7 & 92.8 & 89.5 & 93.5 \\
    & MuSc* & 98.7 & 48.8 & 45.0 & 92.2 & 92.5 & 88.8 & 93.4 \\
    & MuSc*+Ours & 98.8 & 51.7 & 47.4 & 93.1 & 93.1 & 89.1 & 93.7 \\
    & MuSc*+LoRA\cite{hu2022lora} ($r=16, \alpha=16$) & 98.7 & 48.1 & 44.6 & 92.9 & 92.6 & 88.9 & 93.4 \\
    & MuSc*+LoRA\cite{hu2022lora} ($r=16, \alpha=4$) & 98.8 & 49.0 & 46.4 & 93.0 & 92.8 & 89.0 & 93.6 \\
    \bottomrule
    \end{tabular}
  }      \label{tablora}
\end{table*}

\revision{\noindent \textbf{Comparison of Fine-Tuning Strategies.} We thoroughly investigated the possibility of replacing our proposed lightweight adapters with standard Parameter-Efficient Fine-Tuning methods, specifically LoRA, alongside simplifying the proposed loss functions, with the comparative results presented in the newly added Table \ref{tablora} . Our findings indicate that implementing standard LoRA ($r=16, \alpha=16$) with a simplified loss resulted in only marginal performance gains, such as a Pixel-level F1-max of 63.9 on MVTec AD. While reducing the update weight magnitude via a smaller alpha ($r=16, \alpha=4$) improved the F1-max to 67.8, it still falls notably short of our proposed adapter framework's performance of 68.6, a consistent trend also observed on the VisA dataset. This performance gap stems from the label-free setting; during the online self-bootstrapping phase, the model relies on a small warm-up subset of pseudo-normal and pseudo-anomalous images. Because LoRA parameterizes the update of core projection matrices directly within the Vision Foundation Model's (VFM) attention blocks, this deep structural intervention is highly susceptible to overfitting when supervised by pseudo-anomalies, aggressively shifting representations and causing catastrophic forgetting of generalized semantic priors. In contrast, our fine-tuning method, which combines an external module with residual connections, is more conservative. It strictly protects the integrity of the base VFM while preventing the model from fitting to pseudo-anomaly features. Consequently, these results demonstrate the necessity and superiority of our carefully designed adapter and specialized losses for maintaining training stability and achieving optimal calibration in the pseudo-label-driven self-bootstrapping phase.}

%% file: sec/5_Conclusion.tex
\section{Conclusion}
In this paper, we identify a critical yet overlooked limitation in existing Zero-Shot Anomaly Detection (ZSAD) methods: the insufficient anomaly awareness of off-the-shelf Vision Foundation Model (VFM) features. To address this bottleneck, we propose AnoCalib, a unified anomaly-aware feature calibration framework. By inserting lightweight adapters into the VFM and optimizing them with our customized representation learning objectives, AnoCalib explicitly shapes a highly discriminative feature space that separates subtle anomalies from normal regions. Furthermore, we introduce a label-free cold-start self-bootstrapping strategy, which enables efficient and robust test-time adaptation without requiring any target-domain annotations. Extensive experiments on the MVTec AD and VisA datasets demonstrate that AnoCalib acts as a powerful, plug-and-play module. It seamlessly integrates into diverse state-of-the-art ZSAD paradigms (both CLIP-based and discrepancy-based) and consistently achieves significant performance improvements in both anomaly classification and segmentation.